\documentclass[10pt,twocolumn,letterpaper]{article}

\usepackage[pagenumbers]{paperstyle}

\usepackage{microtype}

\newcommand{\myparagraph}[1]{\vspace{.5em}\noindent\textbf{#1}}

\usepackage{amsmath,amssymb,bm}
\usepackage{booktabs,multirow,graphicx}
\usepackage{colortbl}
\usepackage{xspace}
\newcommand{\method}{CHASER\xspace}
\usepackage{pifont}
\definecolor{tickgreen}{HTML}{239290}
\definecolor{crossred}{HTML}{F24639}
\newcommand{\cmark}{{\color{tickgreen}\ding{51}}}
\newcommand{\xmark}{{\color{crossred}\ding{55}}}

\definecolor{linkblue}{rgb}{0.21,0.49,0.74}
\usepackage[pagebackref,breaklinks,colorlinks,allcolors=linkblue]{hyperref}

\title{CHASER: \underline{C}onsistent \underline{H}uman-\underline{A}nchored Metric Reconstruction of People, \underline{S}cene and Cam\underline{e}ra with Motion P\underline{r}iors}

\author{
Zhiyin Qian$^{1}$ \qquad Siwei Zhang \qquad Bharat Lal Bhatnagar$^{2}$ \qquad Federica Bogo$^{1}$ \qquad Siyu Tang$^{1}$\\[0.4em]
$^{1}$ETH Z\"urich \qquad $^{2}$Meta Reality Labs\\[0.4em]
{\normalsize\url{https://mikeqzy.github.io/CHASER}}
}

\begin{document}
\twocolumn[{%
\renewcommand\twocolumn[1][]{#1}%
\maketitle
\begin{center}
\centering
\includegraphics[width=\textwidth]{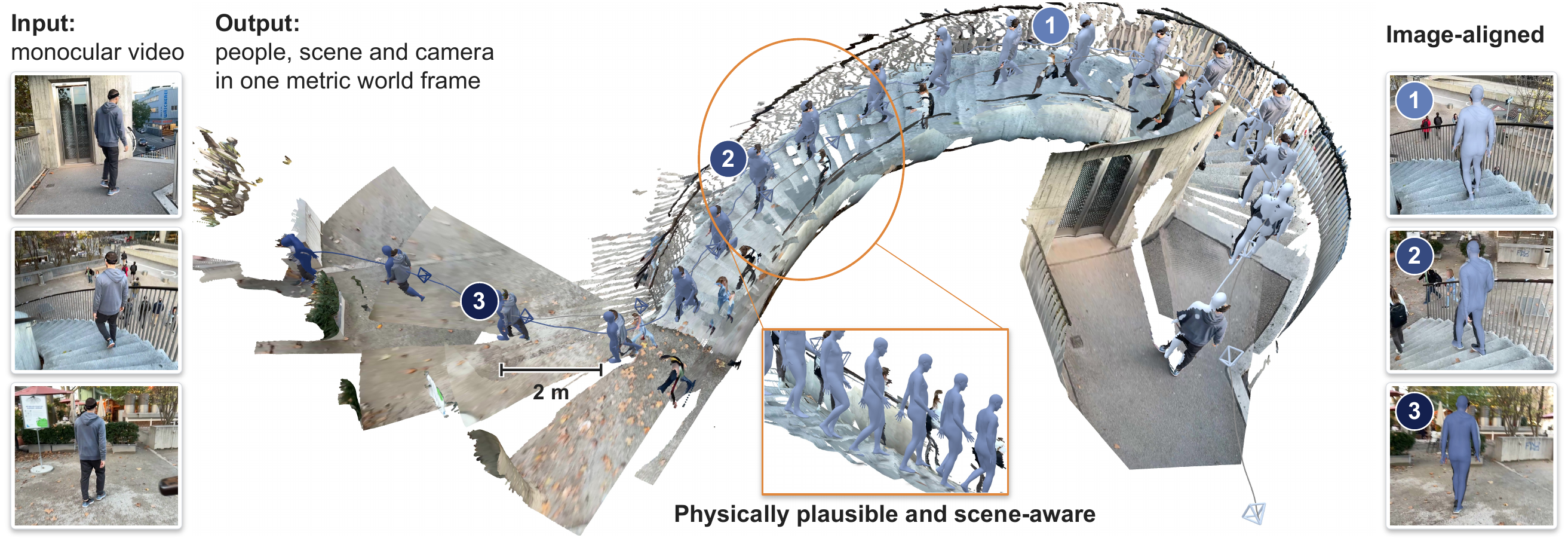}
\captionof{figure}{Given a monocular video captured by a moving camera, \textbf{\method} jointly reconstructs human motion, scene geometry,
and camera trajectory in a common metric world frame. By exploiting complementary geometric, human, and motion priors,
it produces a single, globally consistent reconstruction with
accurate human-scene placement, physically plausible motion, and faithful image alignment.}
\label{fig:teaser}
\end{center}
}]
\begin{abstract}

Jointly reconstructing human motion, scene geometry, and camera trajectories from monocular video in a common metric world frame remains challenging. Despite recent progress, 
existing methods struggle to simultaneously achieve accurate, metric-scale human-scene reconstruction, plausible motion, and faithful image alignment. The scarcity of jointly annotated human-scene data further motivates effective exploitation of complementary geometric, human, and motion priors.
We therefore present \method, a two-stage framework designed to preserve the strengths of these priors while leveraging their complementary information to overcome their individual limitations.
First, we introduce a human-prompted scene reconstruction module that conditions a frozen scene reconstruction backbone on pretrained human features to improve human-scene relative placement; we further leverage estimated human bodies as metric references to recover scene scale through robust, training-free fitting, avoiding learned scale prediction from limited training data.
Second, we incorporate a generative motion prior trained on large-scale motion capture data to recover plausible world-space motion. 
Finally, a learned fusion mechanism combines generated motion with image-aligned observations, while scene-aware guidance encourages physically plausible human-scene interactions. 
Our framework recovers humans, scene, and camera in a unified metric world frame, producing a consistent reconstruction that is accurate, temporally plausible, and aligned with the input video. 
Extensive experiments demonstrate substantial improvements in human motion reconstruction and metric scene accuracy over existing approaches.

\end{abstract}

\section{Introduction}\label{sec:intro}

Recovering 3D human motion from monocular videos is a long-standing problem~\cite{kanazawa2019hmmr,kocabas2020vibe,shin2024wham,shen2024gvhmr}, with the potential to turn large-scale online video collections into a rich source of human behavior datasets in diverse environments. 
Human motion does not occur in isolation: people move within
and interact with their surroundings. Understanding these behaviors requires reconstructing humans, scene,
and camera in a common metric frame, with human motion that is both realistic in the 3D scene and faithful to the input video. 

Joint human-scene reconstruction presents three coupled challenges: recovering metric scene geometry and human placement despite monocular scale ambiguity; reconstructing plausible human motion from noisy or partial image observations; and maintaining consistency between world-space motion and image evidence under camera motion. 
Existing approaches make different trade-offs.
World-grounded human motion models~\cite{shin2024wham,wang2024tram,shen2024gvhmr,li2025genmo,wang2026duomo,qian2026moro} recover plausible motion but often rely on external camera poses and lack scene awareness; some produce separate, mutually inconsistent camera- and world-space motions,
compromising either motion plausibility or image alignment.
General 3D scene reconstruction methods~\cite{wang2024dust3r,leroy2024mast3r,wang2025vggt,wang2025pi3,wang2025cut3r} represent humans only as unstructured point clouds.
Recent joint human-scene reconstruction methods~\cite{chen2026human3r,li2026unish,liu2026josh, shi2026show, sur2026unicon3r, kim2026harmoni} show substantial progress;
however, optimization-based approaches~\cite{liu2026josh} are slow,
while feed-forward methods~\cite{chen2026human3r,li2026unish, shi2026show, sur2026unicon3r, kim2026harmoni} struggle with accurate metric scale, human-scene placement and temporal plausibility.

A fundamental challenge is the scarcity of jointly annotated human-scene data. Large-scale datasets are specialized, yielding separate priors for scene geometry, human pose, and motion. 
3D scene reconstruction models learn strong geometric priors but may struggle with accurate human placement and metric scale. Human mesh recovery (HMR) models, trained on extensive image-pose data, can provide accurate estimates of metric human depth. As shown in \cref{fig:depth_err}, PromptHMR~\cite{wang2025prompthmr} estimates human depth substantially more accurately than Pi3X~\cite{wang2025pi3}, suggesting that reconstructed human bodies can serve as reliable metric references for scene reconstruction. Meanwhile, motion priors learned from large-scale MoCap data provide complementary knowledge about human dynamics.
Whereas recent human-scene reconstruction methods~\cite{chen2026human3r,li2026unish, kim2026harmoni, sur2026unicon3r} already combine scene geometry and per-frame human body priors, the motion prior remains the missing ingredient for temporally plausible motion.
The key is to exploit all three priors jointly for geometric consistency, motion plausibility and image alignment.

Motivated by these insights, we propose \method, a two-stage framework that consistently reconstructs humans, scene, and camera in a common metric world frame (\cref{fig:teaser}).
The first stage leverages human-specific features from a pretrained HMR model~\cite{wang2025prompthmr} to prompt a frozen 3D scene reconstruction backbone~\cite{wang2025pi3}, improving human-scene relative placement while preserving its geometric prior. We further anchor the scene scale to the estimated metric human bodies through a robust, training-free fitting procedure, avoiding learning-based scale prediction from limited human-scene data. This stage produces metric-scale scene geometry, camera trajectories, and image-aligned human poses.
However, the resulting motion inherits temporal noise from per-frame estimates, exhibiting jitter and foot sliding.
The second stage leverages a generative motion prior trained on large-scale MoCap data to recover temporally plausible world-space motion. A learned fusion mechanism corrects the drift of the generated root trajectory toward the observed one, preserving both natural dynamics and image alignment.
Scene geometry is further incorporated through test-time guidance, encouraging physically plausible human-scene interactions.

We extensively evaluate \method on camera, scene, and human motion reconstruction on different datasets.
Our method improves the camera trajectory and substantially reduces human and scene metric depth error compared with its Pi3X backbone. For human motion,
\method is the only method reconstructing scene and camera
while ensuring both plausible and image-aligned motion under moving cameras.
Without using ground-truth camera information, it outperforms the baselines on most
metrics and, on EMDB-2~\cite{kaufmann2023emdb}, surpasses even the strongest motion-centric baseline, DuoMo~\cite{wang2026duomo}, in world-space accuracy.
In summary, our main contributions are:
\begin{itemize}[nosep,leftmargin=*]
\item \method, a framework reconstructing humans, scene and camera in a unified metric frame from monocular videos, yielding both plausible and image-aligned human motion.
\item A human-prompted scene reconstruction  module
that improves human placement within the scene, coupled with a robust, training-free mechanism to estimate human-anchored metric scale.
\item A generative motion refinement module that
fuses generated and observed motions
via a learned gate, and guides them
to match image and 3D scene evidence at test time.
\end{itemize}
Code and models will be released on our project page.

\section{Related Work}\label{sec:related}

\myparagraph{Human mesh recovery (HMR)} estimates the body model parameters~\cite{loper2015smpl,pavlakos2019smplx} in the camera frame from a single image, either by
optimization~\cite{bogo2016smplify,pavlakos2019smplx}, by
regression~\cite{kanazawa2018hmr,zhang2021pymaf,kocabas2021pare,li2022cliff,goel2023hmr2,cai2023smplerx,sarandi2024nlf,patel2025camerahmr,yang2026sam3dbody},
or by hybrid approaches~\cite{kolotouros2019spin,li2021hybrik,kolotouros2021prohmr}.
Recent methods tokenize the pose~\cite{dwivedi2024tokenhmr,fiche2024vqhps,fiche2025mega,saleem2025genhmr} or recover
multiple people in a single pass~\cite{sun2022bev,baradel2024multihmr,fiche2026multihmr2}.
PromptHMR~\cite{wang2025prompthmr} conditions the estimation on spatial and semantic prompts; we use its person tokens and metric bodies
to prompt and anchor the scene reconstruction. Per-frame estimates, however, lack temporal coherence, and even video-based
methods~\cite{kanazawa2019hmmr,kocabas2020vibe,choi2021tcmr} remain confined to the camera frame.

\myparagraph{World-grounded human motion recovery} under a moving camera remains challenging, since human and camera motion
are entangled in the image. Optimization-based
methods~\cite{yuan2022glamr,henning2022bodyslam,ye2023slahmr,kocabas2024pace,li2024coin} jointly estimate human and
camera trajectories under learned motion priors~\cite{rempe2021humor,tevet2023mdm,shafir2024priormdm}, which entails slow
per-video fitting. Regression-based methods~\cite{li2022dnd,sun2023trace,shin2024wham,wang2024tram,yin2024whac,shen2024gvhmr}
instead predict world-frame motion directly and rely on visual odometry~\cite{teed2021droid} for the camera, whose metric
scale is recovered from monocular depth~\cite{wang2024tram} or from the human body~\cite{yin2024whac}. To improve
plausibility under occlusion, generative approaches employ diffusion
models~\cite{stathopoulos2024scorehmr,zhang2024rohm,li2025genmo} or masked modeling~\cite{qian2026moro}. Our refinement
stage builds on the trajectory-aware masked motion prior of MoRo~\cite{qian2026moro}. Closest to our work, DuoMo~\cite{wang2026duomo} lifts camera-space diffusion estimates into the world frame through an estimated camera and refines them with a
world-space diffusion model. Concurrent works refine the temporal dynamics of such estimates~\cite{wei2026htdrefine,kwon2026factorizedhmr}
or address causal inference~\cite{hu2026watch,zhao2026onlinehmr}. These methods do not reconstruct the scene
and depend on separate modules for the camera and its metric scale. In contrast, \method recovers people, scene and camera
within a single metric reconstruction.

\myparagraph{Joint reconstruction of humans and scenes.} People have long served as cues about the scene~\cite{wang2020probes,yi2022mover,pavlakos2022sitcoms}, \eg for camera calibration~\cite{lv2006calibration,zhu2020metrology} and for metric scale estimation~\cite{yin2024whac,yang2025checkerboards,choi2024humancalib}, and scene constraints in turn improve human pose estimation~\cite{hassan2019prox,zhang2021lemo}.
Optimization-based human-scene reconstruction methods use these
cues~\cite{muller2025hsfm,liu2026josh,xue2024hsr,zhang2025odhsr} but tend to be slow and prone to local minima. Feed-forward methods~\cite{rojas2025hamst3r,liu2026josh,chen2026human3r,sur2026unicon3r,li2026unish,kim2026harmoni,song2025metrichmsr}
overcome this limitation by building on 3D reconstruction foundation
models~\cite{wang2024dust3r,leroy2024mast3r,wang2025vggt,wang2025pi3,wang2025cut3r}, which can be adapted through
parameter-efficient modules~\cite{houlsby2019adapter,hu2022lora} or conditioned on camera and depth
priors~\cite{jang2025pow3r,keetha2026mapanything,lin2025promptda}. Concurrent work fine-tunes reconstruction models on
human data~\cite{shi2026show,bright2026wildhsr} or injects human depth priors into dynamic scene
reconstruction~\cite{xiong2025huprior3r}.
Among such joint reconstruction methods, Human3R~\cite{chen2026human3r} adapts CUT3R~\cite{wang2025cut3r} through visual prompt tuning~\cite{jia2022vpt} with
human tokens that it decodes into bodies, and UniCon3R~\cite{sur2026unicon3r} extends it via interaction modeling.
UniSH~\cite{li2026unish} regresses scene scale from scene and human branches, HARMONI~\cite{kim2026harmoni} calibrates
the scale of a frozen Pi3X~\cite{wang2025pi3} with learned 2D keypoints, while MetricHMSR~\cite{song2025metrichmsr}
relies on rendered body depth.
These human-scene reconstruction methods employ no motion priors and derive metric scale from either a reconstruction backbone, a learned regressor, or learned 2D keypoints, which are often trained on limited data. In contrast, our method anchors the scene scale to the human bodies in a training-free manner, leveraging a powerful motion prior for coherent human-scene reconstruction in the world frame.

\section{Method}\label{sec:method}

\begin{figure*}[t]
\centering
\includegraphics[width=0.97\textwidth]{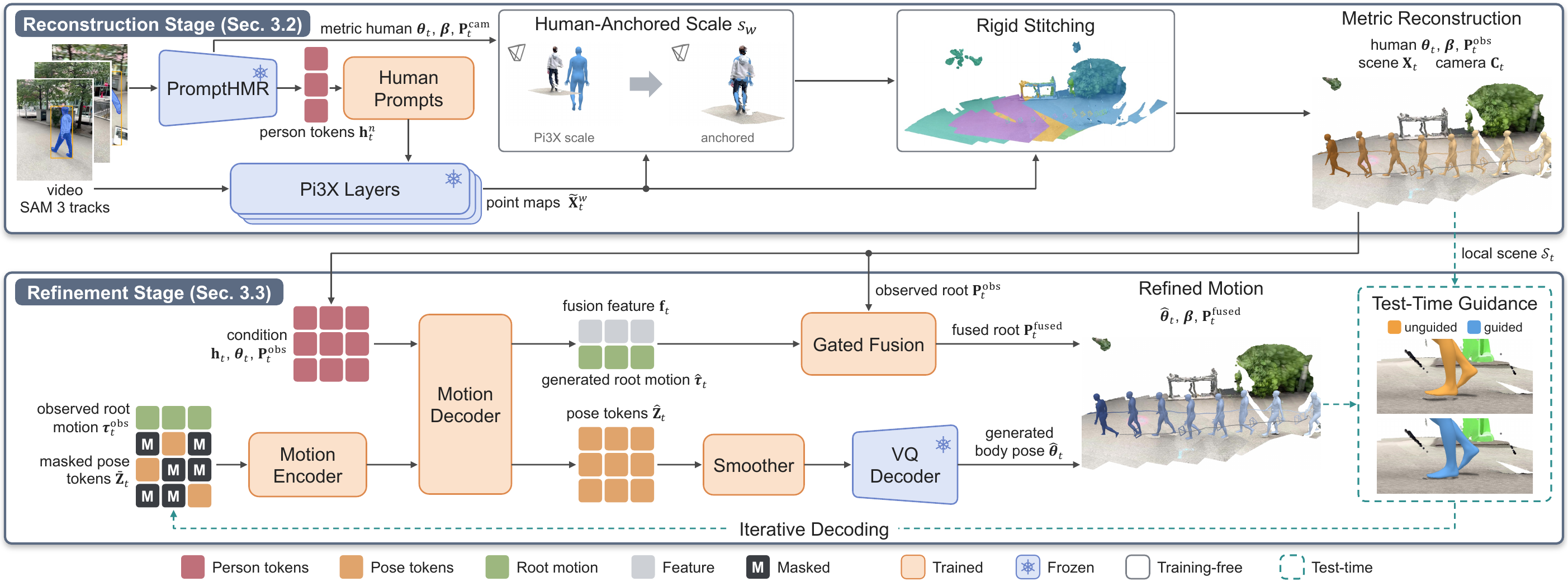}
\caption{\textbf{Overview of \method.} Top: the reconstruction stage (\cref{sec:prompted_recon}) injects the person tokens of
a frozen PromptHMR as prompts into the frozen Pi3X, anchors the scale of each window to the metric bodies and stitches the
windows into a metric reconstruction of people, scene and camera. Bottom: the refinement stage (\cref{sec:motion_refine})
generates the motion with a masked motion prior conditioned on this reconstruction, fuses the generated root motion with the observed
root trajectory through a learned gate and steers the decoding with test-time guidance.}
\label{fig:pipeline}
\end{figure*}

Given a monocular video of one or more people, our goal is to jointly recover in a common metric world frame: 1) the camera
intrinsics $\mathbf{K}_t$ and extrinsics $\mathbf{C}_t\in SE(3)$ of every frame $t$; 2) a 3D point map $\mathbf{X}_t$ of
the scene; 3) the SMPL-X~\cite{pavlakos2019smplx} body pose $\boldsymbol{\theta}^n_t$, shape $\boldsymbol{\beta}^n$ and root
transformation $\mathbf{P}^n_t$ of every person $n$, who is segmented and tracked by SAM~3~\cite{carion2025sam3}. 
As illustrated in \cref{fig:pipeline}, \method consists of two stages. The reconstruction stage (\cref{sec:prompted_recon}) jointly recovers humans, scene and camera and registers them in a common metric frame, providing image-aligned human motion estimates. The refinement stage (\cref{sec:motion_refine}) leverages a generative motion prior conditioned on this reconstruction to recover plausible motion, fuses it with the observed trajectories to preserve image alignment, and applies test-time guidance using image and scene constraints. 

\subsection{Preliminaries}\label{sec:prelim}

\myparagraph{Parametric body model.} We represent each person using SMPL-X~\cite{pavlakos2019smplx}, which deforms a template
mesh of $V=10{,}475$ vertices according to the body pose $\boldsymbol{\theta}\in\mathbb{R}^{21\times 6}$ and the shape $\boldsymbol{\beta}\in\mathbb{R}^{10}$. The root transformation
$\mathbf{P}=(\mathbf{R},\mathbf{t})\in SE(3)$, composed of the global orientation $\mathbf{R}$ and the translation
$\mathbf{t}$, positions this mesh in a chosen coordinate frame. A body estimated in the camera frame with root transformation $\mathbf{P}^{\mathrm{cam},n}_t$ can therefore be lifted to
the world frame by the camera pose: $\mathbf{P}^n_t=\mathbf{C}_t\,\mathbf{P}^{\mathrm{cam},n}_t$.

\myparagraph{3D scene reconstruction.} Pi3X, the metric extension of Pi3~\cite{wang2025pi3}, reconstructs 3D scene geometry and camera trajectories from a set of images in a single forward pass. It predicts pixel-aligned point maps $\tilde{\mathbf{X}}_t$ in the camera frame and camera poses $\tilde{\mathbf{C}}_t$ relative to the first frame. The per-pixel depth $\tilde{z}_t(\mathbf{x})$ and the focal length are subsequently recovered from these point maps. 
Pi3X consists of 36 transformer layers $\mathcal{T}_l$ with alternating frame-wise and global self-attention over DINOv2~\cite{oquab2024dinov2} patch tokens. A metric token predicts a global scale for the reconstruction, which we replace with human-anchored scale estimation.

\myparagraph{Promptable human mesh recovery.} PromptHMR~\cite{wang2025prompthmr} estimates the SMPL-X pose $\boldsymbol{\theta}^n_t$, shape $\boldsymbol{\beta}^n_t$, and metric root transformation $\mathbf{P}^{\mathrm{cam},n}_t$ of each person $n$ in frame $t$, conditioned on a spatial prompt and the camera focal length. We use the tight bounding box of each person's SAM~3 mask as the spatial prompt and obtain the focal length from Pi3X. \method leverages the person token $\mathbf{h}^n_t \in \mathbb{R}^{2048}$ from the PromptHMR decoder, which encodes the body and its metric placement, to guide scene reconstruction, while using the estimated metric bodies to anchor the scene scale.

\subsection{Human-Prompted Scene Reconstruction}\label{sec:prompted_recon}

\begin{figure}[t]
\centering
\includegraphics[width=0.8\columnwidth]{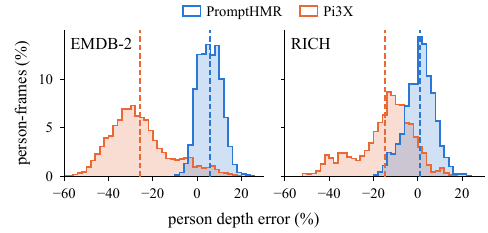}
\caption{Person depth error of PromptHMR and Pi3X on EMDB-2 and RICH, given as $100\ln(\hat z/z)$ per person and frame
over the visible pixels of the person. Dashed lines mark the means.}
\label{fig:depth_err}
\end{figure}

HMR models learn metric human size and depth from large-scale annotated body data, whereas scene
reconstruction models infer metric scale from the appearance of the entire scene. 
As \cref{fig:depth_err} shows, PromptHMR overestimates human depth by only 5.7 and 0.9\% on EMDB-2 and RICH, respectively, while Pi3X underestimates it by 25.6 and 14.7\%.
Motivated by this observation, we therefore exploit the more reliable human priors in two complementary ways, decoupling the geometric reconstruction from the metric scale estimation while keeping both models frozen. 
First, \emph{human prompts} inject PromptHMR's human tokens into Pi3X to improve the reconstructed geometry and human-scene placement. Second, \emph{human-anchored scale} uses the metric bodies to calibrate the metric scale without a learned predictor. We evaluate their individual contributions in \cref{tab:ablation}a.

\myparagraph{Human prompts.} Pi3X learns a strong geometric prior from large-scale 3D data, while PromptHMR carries complementary information about the body and its metric placement. 
To leverage this information without fine-tuning the geometric backbone on less diverse synthetic human-scene data~\cite{black2023bedlam,tesch2025bedlam2}, we inject human prompts into every transformer layer of the frozen Pi3X via visual prompt tuning~\cite{jia2022vpt}. 
At layer $\mathcal{T}_l$, a two-layer MLP $\phi_{\text{prompt}}$, shared across layers, generates one prompt per visible person from its human token $\mathbf{h}^n_t$ and a learned layer embedding $\mathbf{e}_l$.
The prompts are appended to the scene tokens $\mathbf{F}_{t,l}$ as input to the next transformer layer,
\begin{equation}
\begin{aligned}
\mathbf{p}^n_{t,l}&=\phi_{\text{prompt}}\big(\mathbf{h}^n_t+\mathbf{e}_l\big),\\
\big[\mathbf{F}_{t,l+1};\,\cdot\,\big]&=\mathcal{T}_l\big(\big[\mathbf{F}_{t,l};\{\mathbf{p}^n_{t,l}\}_n\big]\big).
\end{aligned}
\label{eq:prompt}
\end{equation}
The scene tokens thus attend to the prompts as additional keys and values. 
Each prompt carries the rotary position~\cite{su2024roformer} of the patch that contains the pelvis of its person. 
Since only $\phi_{\text{prompt}}$ and the layer embeddings are trained, our parameter-efficient design preserves the pretrained geometric prior while improving human-scene relative placement. 
However, human prompts alone do not explicitly correct the global metric scale. 
Unlike Human3R~\cite{chen2026human3r}, which decodes human bodies from the scene reconstruction backbone, and thus inherits its metric scale errors, we retain independently estimated metric bodies from PromptHMR  as external references for scale calibration, as described next.

\myparagraph{Human-anchored scale.} 
We use the estimated metric bodies from PromptHMR to calibrate the scale of the prompted scene reconstruction. Unlike Pi3X, which predicts scale from scene appearance, or UniSH~\cite{li2026unish}, which learns to refine scale from human and scene features using limited human-scene data, our approach estimates scale directly without training a predictor. 
At pixels belonging to a visible person, Pi3X obtains depth from its 3D point map, while PromptHMR provides metric depth from the rendered human mesh. The ratio between these depths yields a multiplicative scale correction for the Pi3X reconstruction.
To process long videos, we apply Pi3X to overlapping windows and denote by $\tilde z^w_t$ the depth of frame $t$ in window $w$. Within each window, every person $n$ visible in frame $t$ provides a scale estimate $s^n_t$ with
$\log s^n_t=\operatorname{med}_{\mathbf{x}\in\mathcal{X}^n_t}\log\big(z^n_t(\mathbf{x})/\tilde z^w_t(\mathbf{x})\big)$, where $z^n_t$ is the depth of the PromptHMR body and $\mathcal{X}^n_t$ contains the pixels covered by both the person's SAM~3 mask and visible body surface, excluding occluded body parts. 
We obtain the human-anchored window scale $s_w$ by setting $\log s_w$ to the median of $\log s_t^n$ across all people and frames within the window, reducing sensitivity to inaccurate individual body estimates. We then scale the point maps and camera translations by $s_w$ and rigidly register consecutive windows using their overlapping frames. Windows without sufficient human observations inherit the scale of the nearest anchored window. By anchoring each window independently, we limit scale error accumulation over long sequences.

\subsection{Generative Motion Refinement}\label{sec:motion_refine}

The reconstruction stage lifts every camera-frame body to the world frame using the stitched camera trajectory,
$\mathbf{P}^{\mathrm{obs},n}_t=\mathbf{C}_t\,\mathbf{P}^{\mathrm{cam},n}_t$. The resulting observed human root trajectory over time, together with the per-frame body poses, forms an initial world-space motion that is image-aligned but temporally noisy, with unreliable poses under occlusion or truncation. 
To recover plausible motion, we condition a masked generative motion model on these observations to generate temporally coherent local body poses and root motion. However, the generated root motion introduces global trajectory drift~\cite{shin2024wham,shen2024gvhmr,li2025genmo,wang2026duomo}. Therefore, we introduce a \emph{gated fusion} that combines the generated root motion with the observed root trajectory $\mathbf{P}^{\mathrm{obs}}_t$ into a single, plausible and image-aligned root trajectory $\mathbf{P}^{\mathrm{fused}}_t$.
Using detected 2D keypoints and reconstructed scene geometry, test-time guidance further constrains the motion and refines human-scene interaction plausibility.
We omit the person index $n$ below.

\myparagraph{Conditioned generative motion prior.}
Following TokenHMR and MoRo~\cite{dwivedi2024tokenhmr,qian2026moro}, we represent local body poses using discrete tokens $\mathbf{Z}_t$, encoded from $\boldsymbol{\theta}_t$ by a frozen VQ-VAE~\cite{oord2017vqvae} pretrained in~\cite{qian2026moro} with a Perceiver-style encoder~\cite{jaegle2021perceiver}. 
Human root motion is represented by the relative transformation between consecutive root transformations $\mathbf{P}_t=(\mathbf{R}_t,\mathbf{t}_t)$, expressed in the local coordinate frame:
\begin{equation}
\boldsymbol{\tau}_t=\big(\Delta\mathbf{R}_t,\Delta\mathbf{t}_t\big)=\big(\mathbf{R}_t^{\top}\mathbf{R}_{t+1},\;\mathbf{R}_t^{\top}(\mathbf{t}_{t+1}-\mathbf{t}_t)\big).
\label{eq:root_motion}
\end{equation}
This representation is invariant to the world coordinate frame. We compute the observed root motion $\boldsymbol{\tau}^{\mathrm{obs}}_t$ from the root trajectory $\mathbf{P}^{\mathrm{obs}}_t$ reconstructed in the first stage.

We adopt the masked motion encoder-decoder architecture of MoRo~\cite{qian2026moro}. The encoder, pretrained on MoCap data, captures a prior over natural motion dynamics, while the decoder generates motion conditioned on the reconstructed human token $\mathbf{h}_t$, body pose $\boldsymbol{\theta}_t$, and observed root motion $\boldsymbol{\tau}^{\mathrm{obs}}_t$. Starting from masked pose tokens, the decoder predicts pose tokens $\hat{\mathbf{Z}}_t$, root motion $\hat{\boldsymbol{\tau}}_t$, foot-contact probabilities, and features $\mathbf{f}_t$ for gated fusion. The predicted pose tokens are fed into a learned smoother and decoded into body poses $\hat{\boldsymbol{\theta}}_t$. Further architectural details are provided in the Sup.~Mat.

\begin{figure}[t]
\centering
\includegraphics[width=0.8\columnwidth]{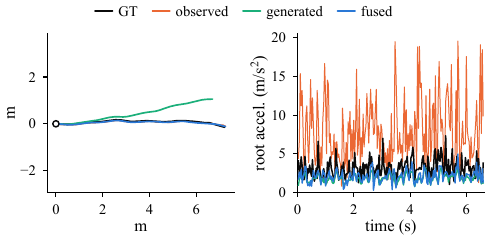}
\caption{Observed, generated and fused root trajectories on a segment of EMDB-2. Left: top
view. Right: root acceleration.}
\label{fig:fusion}
\end{figure}

\myparagraph{Gated fusion.} 
Integrating the generated root motion $\hat{\boldsymbol{\tau}}_t$ yields temporally plausible trajectories that accumulate drift, while the observed root trajectory $\mathbf{P}^{\mathrm{obs}}_t$ remains image-aligned but noisy. To combine their complementary strengths, we introduce a learned gated fusion that recursively corrects the generated trajectory toward the observations. 
Specifically, the generated root motion $\hat{\boldsymbol{\tau}}_{t-1}$ advances the previous fused state $\mathbf{P}^{\mathrm{fused}}_{t-1}=(\mathbf{R}^{\mathrm{fused}}_{t-1},\mathbf{t}^{\mathrm{fused}}_{t-1})$ to a predicted state $\hat{\mathbf{R}}_t=\mathbf{R}^{\mathrm{fused}}_{t-1}\Delta\hat{\mathbf{R}}_{t-1}$ and $\hat{\mathbf{t}}_t=\mathbf{t}^{\mathrm{fused}}_{t-1}+\mathbf{R}^{\mathrm{fused}}_{t-1}\Delta\hat{\mathbf{t}}_{t-1}$. We then fuse this prediction with the observed root transformation:
\begin{equation}
\begin{aligned}
\mathbf{R}^{\mathrm{fused}}_t&=\hat{\mathbf{R}}_t\exp\!\Big(\alpha^{\mathrm{rot}}_t\log\big(\hat{\mathbf{R}}_t^{\top}\mathbf{R}^{\mathrm{obs}}_t\big)\Big),\\
\mathbf{t}^{\mathrm{fused}}_t&=\hat{\mathbf{t}}_t+\big(\alpha^{\parallel}_t\boldsymbol{\Pi}_t+\alpha^{\perp}_t(\mathbf{I}-\boldsymbol{\Pi}_t)\big)\big(\mathbf{t}^{\mathrm{obs}}_t-\hat{\mathbf{t}}_t\big),
\end{aligned}
\label{eq:fusion}
\end{equation}
where $\mathbf{r}_t$ is the unit viewing direction from the camera toward the observed pelvis, expressed in world coordinates, and $\boldsymbol{\Pi}_t=\mathbf{r}_t\mathbf{r}_t^\top$ projects the difference between observed and predicted root translations onto this direction. Since the pelvis location is more reliably constrained perpendicular to the viewing direction than along depth, separate gates $\alpha_t^\parallel$ and $\alpha_t^\perp$ allow the fusion to preserve image alignment while suppressing depth noise. The rotation gate $\alpha_t^{\mathrm{rot}}$ similarly controls the correction of root orientation. A lightweight MLP predicts these gates from the decoder feature $\mathbf{f}_t$ and the discrepancy between predicted and observed roots. As shown in \cref{fig:fusion}, fusion reduces both observation jitter and generative trajectory drift. 
At test time, we apply the fusion forward and backward in time and average both results to reduce temporal lag. The final motion combines the fused root trajectory $\mathbf{P}^{\mathrm{fused}}_t$, generated body pose $\hat{\boldsymbol{\theta}}_t$ and shape $\boldsymbol{\beta}$.

\myparagraph{Test-time guidance.} 
Following MoRo~\cite{qian2026moro}, we iteratively decode masked pose tokens in five MaskGIT~\cite{chang2022maskgit} steps. To improve image alignment and physical plausibility, we guide the Gumbel-softmax-relaxed token logits and predicted root motion at each decoding step using:
\begin{equation}
\begin{aligned}
E={}&\lambda_{\mathrm{2D}}E_{\mathrm{2D}}+\lambda_{\mathrm{slide}}E_{\mathrm{slide}}+\lambda_{\mathrm{root}}E_{\mathrm{root}}\\
&+\lambda_{\mathrm{col}}E_{\mathrm{col}}+\lambda_{\mathrm{con}}E_{\mathrm{con}},
\end{aligned}
\label{eq:guidance}
\end{equation}
where $E_{\mathrm{2D}}$ penalizes reprojection errors against detected 2D keypoints~\cite{xu2024vitposepp}, $E_{\mathrm{slide}}$ penalizes foot sliding during predicted foot-ground contact, and $E_{\mathrm{root}}$ regularizes the guided root motion toward the decoded prediction.
For \emph{scene-aware guidance}, we construct a local scene $\mathcal{S}_t$ by aggregating the reconstructed point maps $\mathbf{X}_t$ of neighboring frames, keeping high-confidence points outside the human masks and recovering otherwise occluded surfaces. The collision energy $E_{\mathrm{col}}$ penalizes body-scene penetration leveraging~\cite{mihajlovic2025volumetricsmpl}, while $E_{\mathrm{con}}$ encourages predicted foot contacts with the scene. All guidance terms act on the fused motion using reconstructed rather than ground-truth scene geometry. Further details are provided in the Sup.~Mat.

\subsection{Training}\label{sec:train}

\myparagraph{Datasets.} Due to the scarcity of annotated human-scene data, both stages are trained on synthetic datasets BEDLAM~\cite{black2023bedlam} and BEDLAM2~\cite{tesch2025bedlam2}, which provide ground-truth depth, camera poses and SMPL-X bodies in the world frame. To bridge the synthetic-to-real domain gap, the refinement stage additionally trains on real videos of the EgoBody training split~\cite{zhang2022egobody}, while its motion encoder and
smoother are pretrained on the large-scale MoCap dataset AMASS~\cite{mahmood2019amass}.

\myparagraph{Training losses.} The reconstruction stage optimizes only $\phi_{\text{prompt}}$ and the layer embeddings
under the point map and camera losses of Pi3X~\cite{wang2025pi3}, which we evaluate after the scale alignment so
that the metric scale remains determined by the anchoring alone. The refinement stage is trained by masked
modeling~\cite{qian2026moro,chang2022maskgit}, combining a cross-entropy loss on the local pose tokens with geometric losses on
the decoded rotations, the root motion, the world-frame joints and their velocities, the reprojection of the fused joints
and the foot contacts. 
Please refer to the Sup.~Mat.\@ for more details.

\section{Experiments}\label{sec:experiments}

We evaluate \method on camera and scene reconstruction in \cref{sec:recon}, human motion reconstruction in
\cref{sec:motion}, and ablate its components in \cref{sec:ablation}.

\subsection{Camera and Scene Reconstruction}\label{sec:recon}

\begin{table*}[t]
\centering
\caption{\textbf{Quantitative results of camera and scene reconstruction.} Camera trajectory on EMDB-2, depth on SLOPER4D and RICH.
Best in \textbf{bold}, second best \underline{underlined}.}
\label{tab:scene}
\setlength{\tabcolsep}{3pt}
\setlength{\aboverulesep}{0pt}
\setlength{\belowrulesep}{0pt}
\renewcommand{\arraystretch}{1.0}
\resizebox{0.85\textwidth}{!}{%
\begin{tabular}{lcc|cccccc|cccccc}
\toprule
 & \multicolumn{2}{c|}{EMDB-2} & \multicolumn{6}{c|}{SLOPER4D} & \multicolumn{6}{c}{RICH} \\
\cmidrule(lr){2-3} \cmidrule(lr){4-9} \cmidrule(lr){10-15}
 & \multicolumn{2}{c|}{Camera} & \multicolumn{2}{c}{Human, aligned} & \multicolumn{2}{c}{Scene, aligned} & \multicolumn{2}{c|}{Scene, metric} & \multicolumn{2}{c}{Human, aligned} & \multicolumn{2}{c}{Scene, aligned} & \multicolumn{2}{c}{Scene, metric} \\
\cmidrule(lr){2-3} \cmidrule(lr){4-5} \cmidrule(lr){6-7} \cmidrule(lr){8-9} \cmidrule(lr){10-11} \cmidrule(lr){12-13} \cmidrule(lr){14-15}
Method & ATE$\downarrow$ & RRE$\downarrow$ & AbsRel$\downarrow$ & $\delta_{1.25}\uparrow$ & AbsRel$\downarrow$ & $\delta_{1.25}\uparrow$ & AbsRel$\downarrow$ & $\delta_{1.25}\uparrow$ & AbsRel$\downarrow$ & $\delta_{1.25}\uparrow$ & AbsRel$\downarrow$ & $\delta_{1.25}\uparrow$ & AbsRel$\downarrow$ & $\delta_{1.25}\uparrow$ \\
\midrule
CUT3R~\cite{wang2025cut3r} & 7.823 & 5.909 & 18.84 & 80.4 & 12.36 & 86.9 & 28.64 & 39.2 & 5.91 & 96.9 & 5.79 & 93.6 & 15.44 & 76.0 \\
TTT3R~\cite{chen2026ttt3r} & 1.055 & 1.292 & 20.14 & 77.5 & 12.04 & 86.7 & 28.53 & 34.9 & 5.61 & 97.7 & 5.24 & 94.7 & 15.14 & 76.5 \\
Human3R~\cite{chen2026human3r} & 1.099 & 1.251 & 19.14 & 79.1 & 12.08 & 86.6 & 27.53 & 37.2 & 5.55 & \underline{98.0} & 5.21 & 94.7 & 15.19 & 76.3 \\
MapAnything~\cite{keetha2026mapanything} & 1.519 & 1.846 & 17.49 & 82.7 & 12.12 & 90.5 & 32.00 & 31.8 & 6.45 & 97.8 & 5.05 & \underline{96.9} & 22.24 & 42.7 \\
Pi3X~\cite{wang2025pi3} & \underline{0.508} & \underline{0.582} & \underline{4.78} & \underline{99.2} & \underline{7.12} & \underline{96.3} & \underline{20.80} & \underline{49.8} & \underline{4.46} & \textbf{99.8} & \underline{3.68} & \textbf{97.3} & \underline{12.39} & \underline{83.5} \\
\rowcolor[gray]{.92} \textbf{Ours} & \textbf{0.294} & \textbf{0.577} & \textbf{3.32} & \textbf{99.8} & \textbf{5.99} & \textbf{97.2} & \textbf{7.22} & \textbf{96.5} & \textbf{3.28} & \textbf{99.8} & \textbf{3.46} & 96.8 & \textbf{7.72} & \textbf{96.4} \\
\bottomrule
\end{tabular}}
\end{table*}

We evaluate camera reconstruction on EMDB-2~\cite{kaufmann2023emdb}, whose hand-held recordings exhibit substantial camera
motion, and report, following Pi3~\cite{wang2025pi3}, the absolute trajectory error (ATE) after Sim(3) alignment together
with the relative rotation error (RRE) over 30-frame intervals. The depth accuracy of both the scene and humans is
assessed on SLOPER4D~\cite{dai2023sloper4d}, which provides per-frame LiDAR scans, and on RICH~\cite{huang2022rich},
where we augment static scene scans with rendered ground-truth human body meshes. In line with
CUT3R~\cite{wang2025cut3r}, Pi3~\cite{wang2025pi3} and Human3R~\cite{chen2026human3r}, we report the absolute relative
error (AbsRel) and the percentage of depths within a factor of 1.25 of the ground truth ($\delta_{1.25}$), under three protocols: (1) scale-aligned scene depth, evaluated over the entire scene after per-clip scale alignment to assess geometric accuracy independently of metric scale; (2) metric scene depth, evaluated without scale alignment to assess absolute metric accuracy; and (3) scale-aligned human depth, evaluated on human regions using the scale factor fitted to the entire scene, to assess human-scene relative depth accuracy.

As \cref{tab:scene} shows, \method achieves the most accurate camera trajectory and metric depth on all benchmarks.
Compared with Pi3X~\cite{wang2025pi3}, the most direct baseline on which our reconstruction stage builds, it reduces the
metric depth error by \textbf{65\%} on SLOPER4D, which we attribute to the human-anchored scale. The improvement extends
beyond the metric scale. Even after the per-clip scale alignment, the depth error on the human region decreases
substantially, which indicates a more accurate placement of humans within the scene. These results suggest that the
human-anchored scale and the human prompts provide complementary benefits.

\subsection{Human Motion Reconstruction}\label{sec:motion}

\begin{table*}[t]
\centering
\caption{\textbf{Quantitative results of world-grounded human motion on EMDB-2 and RICH, for methods without (w/o)
and with (w/) scene reconstruction.} GT input: whether the method receives the ground-truth camera intrinsics (Int.) or extrinsics (Ext.), with (\cmark)
on RICH only.
Best in \textbf{bold}, second best \underline{underlined}.
WHAM, GVHMR, GEM and DuoMo are reported with their world-space predictions. $^\dagger$Reported by the authors. All other
baselines are run from their released code and scored with a single evaluation script.}
\label{tab:motion}
\setlength{\tabcolsep}{3pt}
\setlength{\aboverulesep}{0pt}
\setlength{\belowrulesep}{0pt}
\renewcommand{\arraystretch}{1.0}
\resizebox{\textwidth}{!}{%
\begin{tabular}{clcc|ccccccc|ccccccc}
\toprule
 & & \multicolumn{2}{c|}{GT input} & \multicolumn{7}{c|}{EMDB-2} & \multicolumn{7}{c}{RICH} \\
\cmidrule(lr){3-4} \cmidrule(lr){5-11} \cmidrule(lr){12-18}
  & Method & Int. & Ext. & W-MPJPE$\downarrow$ & WA-MPJPE$\downarrow$ & RTE$\downarrow$ & Jitter$\downarrow$ & FS$\downarrow$ & Reproj.$\downarrow$ & PCK$\uparrow$ & W-MPJPE$\downarrow$ & WA-MPJPE$\downarrow$ & RTE$\downarrow$ & Jitter$\downarrow$ & FS$\downarrow$ & Reproj.$\downarrow$ & PCK$\uparrow$ \\
\midrule
  & WHAM~\cite{shin2024wham} & \xmark & \cmark & 334.6 & 130.6 & 4.1 & 21.0 & 4.4 & 3458 & 0.6 & 193.0 & 113.1 & 4.5 & 18.9 & 3.7 & 168.5 & 16.6 \\
  & TRAM~\cite{wang2024tram} & \cmark & (\cmark) & 214.2 & 74.7 & 1.4 & 17.8 & 10.9 & 30.0 & 89.1 & 156.4 & 97.2 & 2.2 & 14.6 & 11.5 & 31.0 & 80.6 \\
  & GVHMR~\cite{shen2024gvhmr} & (\cmark) & \cmark & 274.9 & 110.6 & 1.9 & 16.2 & \textbf{3.5} & 1232 & 0.7 & 126.3 & 78.8 & 2.4 & 12.8 & \textbf{3.0} & 93.5 & 32.3 \\
  & PromptHMR-Vid~\cite{wang2025prompthmr} & \xmark & \cmark & 220.6 & 82.0 & \textbf{0.7} & 20.6 & 6.5 & 242.6 & 47.4 & 113.8 & 71.4 & 1.7 & 19.8 & 4.3 & 43.1 & 63.5 \\
  & GEM~\cite{li2025genmo} & (\cmark) & \cmark & 190.9 & 71.4 & \underline{0.9} & 19.0 & 9.5 & 165.0 & 7.5 & 129.4 & 81.0 & 2.1 & 17.6 & 7.1 & 81.7 & 14.3 \\
\multirow{-6}{*}{\rotatebox[origin=c]{90}{w/o scene}}  & DuoMo~\cite{wang2026duomo} & \cmark & (\cmark) & 166.5 & 66.9 & 1.2 & \underline{8.4} & \underline{3.8} & 1045 & 12.4 & \textbf{77.6} & \textbf{52.3} & \underline{1.3} & \underline{5.3} & \underline{3.1} & 35.2 & 75.0 \\
\midrule
  & JOSH$^\dagger$~\cite{liu2026josh} & \xmark & \xmark & 174.7 & 68.9 & 1.3 & 9.1 & 12.1 & -- & -- & -- & -- & -- & -- & -- & -- & -- \\
  & UniSH$^\dagger$~\cite{li2026unish} & \xmark & \xmark & 270.1 & 118.5 & 5.8 & -- & -- & -- & -- & 183.2 & 118.1 & 4.8 & -- & -- & -- & -- \\
  & SHOW$^\dagger$~\cite{shi2026show} & \xmark & \xmark & 262.3 & 109.1 & 2.1 & -- & -- & -- & -- & 172.7 & 107.3 & 2.2 & -- & -- & -- & -- \\
  & UniCon3R$^\dagger$~\cite{sur2026unicon3r} & \xmark & \xmark & 285.6 & 113.7 & 2.3 & -- & -- & -- & -- & 129.8 & 81.5 & 1.7 & -- & -- & -- & -- \\
  & HARMONI$^\dagger$~\cite{kim2026harmoni} & \xmark & \xmark & 214.4 & 83.6 & 1.4 & -- & -- & -- & -- & 132.4 & 84.9 & 2.6 & -- & -- & -- & -- \\
  & Human3R~\cite{chen2026human3r} & \xmark & \xmark & 269.7 & 112.2 & 2.2 & 225.0 & 31.6 & 48.1 & 65.1 & 184.5 & 109.9 & 3.3 & 164.2 & 25.9 & 68.0 & 47.2 \\
\cmidrule(l){2-18}
\rowcolor[gray]{.92} \cellcolor{white} & Ours-Recon & \xmark & \xmark & \textbf{149.2} & \textbf{56.2} & 1.4 & 81.0 & 14.1 & \textbf{18.4} & \textbf{96.3} & 110.8 & 73.1 & 1.5 & 129.6 & 19.7 & \textbf{23.0} & \textbf{88.6} \\
\rowcolor[gray]{.92} \cellcolor{white}\multirow{-8}{*}{\rotatebox[origin=c]{90}{w/ scene}} & \textbf{Ours} & \xmark & \xmark & \underline{163.4} & \underline{61.8} & 1.4 & \textbf{5.9} & 4.8 & \underline{22.0} & \underline{94.3} & \underline{92.0} & \underline{59.5} & \textbf{1.1} & \textbf{3.9} & 4.1 & \underline{26.2} & \underline{85.6} \\
\bottomrule
\end{tabular}}
\end{table*}

Following WHAM~\cite{shin2024wham}, we evaluate human motion on EMDB-2 and RICH by the world-space 3D body joint errors W-MPJPE and WA-MPJPE, the root translation error (RTE), and, as measures of plausibility, motion jitter and foot sliding (FS).
Since these metrics do not reflect whether the motion is aligned with the image, we additionally project it through the camera of each method and report the 2D reprojection error (Reproj.), the mean pixel distance between the projected and the ground-truth 2D joints, and PCK@0.05, the percentage of joints projected within 5\,\% of the ground-truth bounding-box size from their true location.
We compare against world-grounded motion estimators with no scene reconstruction~\cite{shin2024wham,wang2024tram,shen2024gvhmr,wang2025prompthmr,li2025genmo,wang2026duomo}, and against joint human-scene reconstruction methods~\cite{liu2026josh,li2026unish,shi2026show,sur2026unicon3r,kim2026harmoni,chen2026human3r}, and report both our reconstruction stage (Ours-Recon) and our full model (Ours).
The baselines are evaluated in their published settings, some of which use ground-truth camera information as indicated in \cref{tab:motion}, whereas our method estimates them.
The Sup.~Mat.\@ details the evaluation protocol and the settings of each baseline.

As \cref{tab:motion} shows, \method outperforms all world-grounded motion estimators on EMDB-2 in W-MPJPE and WA-MPJPE, including the strongest baseline DuoMo~\cite{wang2026duomo}. 
Our RTE appears higher, as the rigid alignment of RTE cannot correct the depth error inherited from PromptHMR.
Beyond world-space accuracy, \method recovers a single motion that is both temporally plausible and image-aligned, unlike several methods~\cite{shin2024wham,shen2024gvhmr,li2025genmo,wang2026duomo} that produce separate, inconsistent camera-space and world-space motions.
We report their world-space predictions in \cref{tab:motion} and provide their camera-space results in the Sup.~Mat. Despite their plausible motion, the world-space predictions exhibit poor image alignment, with PCK below 13\% on EMDB-2, while the camera-space predictions are better aligned with images but less temporally stable. In contrast, our motion prior together with the gated fusion strategy preserves image alignment while maintaining plausible motion, achieving \textbf{94.3\%} PCK. Furthermore, unlike DuoMo, our method jointly reconstructs human motion, scene geometry, and camera trajectories.
On RICH, we achieve the lowest RTE but rank second to DuoMo in W-MPJPE and WA-MPJPE, where DuoMo uses ground-truth camera information. 

Existing joint human-scene reconstruction methods trail dedicated world-grounded motion estimators in motion accuracy, whereas our method closes this gap.
Compared with the joint reconstruction methods, we achieve a substantially higher accuracy on both datasets, reducing W-MPJPE by \textbf{24\%} over the strongest feed-forward baseline, HARMONI~\cite{kim2026harmoni}, on EMDB-2.
Unlike our approach, these baselines do not leverage any motion prior. Those reporting motion plausibility metrics (JOSH~\cite{liu2026josh} and Human3R~\cite{chen2026human3r}) exhibit higher jitter and foot sliding than ours, with particularly severe artifacts in Human3R.
Notably, our reconstruction stage alone already outperforms them all in world-space accuracy, highlighting the benefits of the proposed human prompting and human-anchored scale (see the ablation in \cref{sec:ablation}).
The refinement stage then substantially reduces jitter and foot sliding, at the cost of a slightly higher reprojection error, which reflects the known trade-off between per-frame alignment and temporal plausibility~\cite{choi2021tcmr}.

\begin{figure*}[t]
\centering
\includegraphics[width=\textwidth]{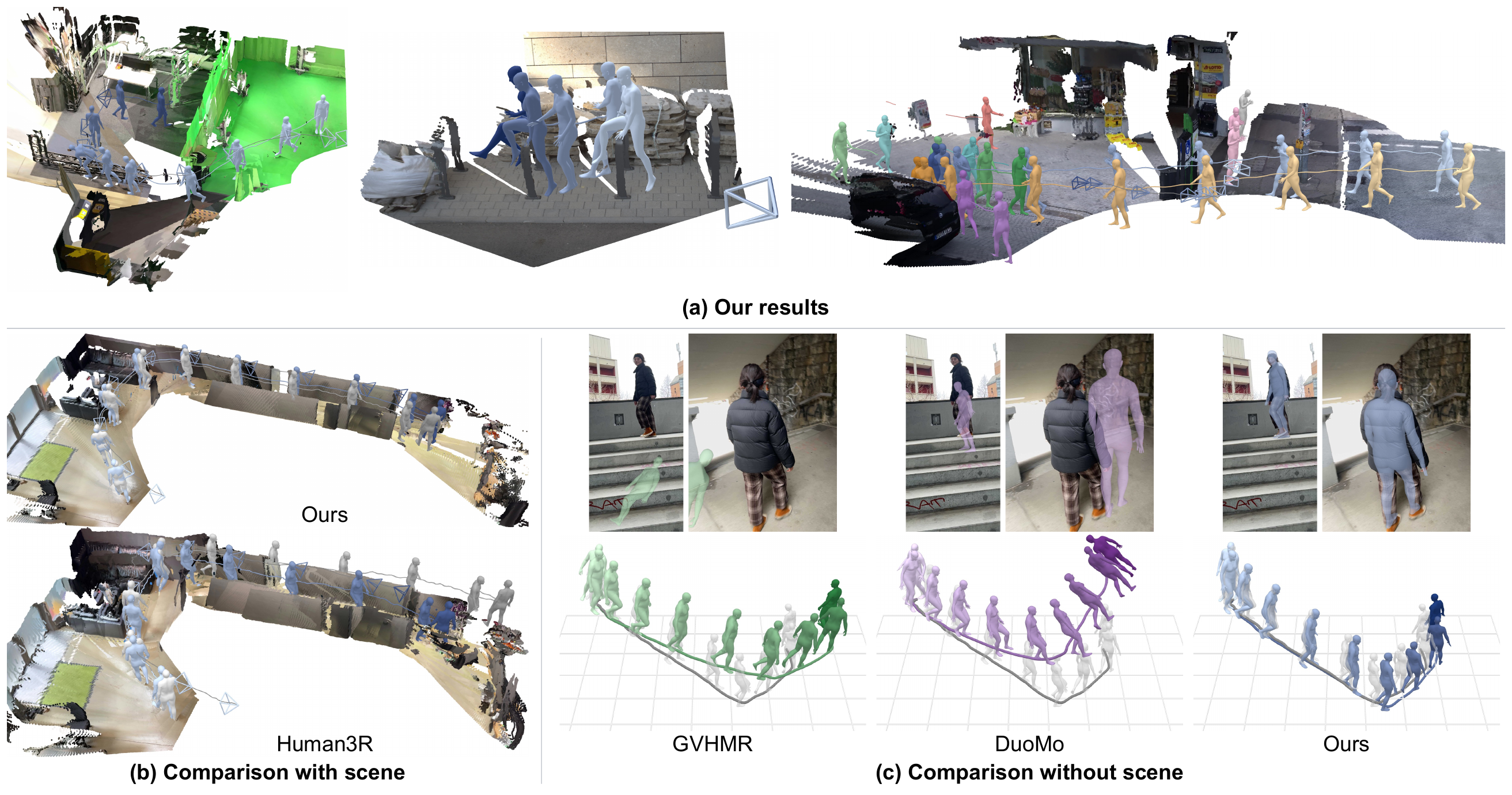}
\caption{\textbf{Qualitative results.} (a) \method on EMDB-2, RICH and 3DPW~\cite{vonmarcard2018_3dpw}. (b) \method and Human3R on EMDB-2. (c) GVHMR, DuoMo and \method on EMDB-2, projected into the first and last frame (top) and shown in the world frame (bottom). Bodies and cameras darken over time, and the ground truth is shown in gray. Best viewed zoomed in.}
\label{fig:qualitative}
\end{figure*}

\cref{fig:qualitative} presents qualitative results.
As \cref{fig:qualitative}a illustrates, \method recovers people, scene and camera in a common metric frame across diverse scenarios, including a moving camera indoors, close human-scene contact and a crowded street.
In \cref{fig:qualitative}b, our motion follows the ground truth along the entire corridor, whereas the motion of Human3R progressively deviates and the ground truth eventually leaves its reconstructed corridor, revealing errors in its metric scale and human-scene placement.
In \cref{fig:qualitative}c, our motion remains aligned with the image and the ground-truth trajectory, whereas GVHMR and DuoMo depart from both.
Beyond these examples, our motion prior infills plausible motion under partial observation, for which the Sup.~Mat.\@ provides quantitative and qualitative results.
We strongly encourage the reader to visit the project page for video results, including in-the-wild online videos, and an interactive 3D viewer.

\subsection{Ablation Study}\label{sec:ablation}

\begin{table*}[t]
\centering
\setlength{\tabcolsep}{3pt}
\resizebox{\textwidth}{!}{%
\begin{tabular}[t]{@{}c@{}}
(a) Reconstruction stage\\[3pt]
\begin{tabular}{ccccc}
\toprule
Prompts & Metric scale & W$\downarrow$ & WA$\downarrow$ & RTE$\downarrow$ \\
\midrule
\xmark & Pi3X & 340.2 & 119.4 & 3.42 \\
\xmark & Anchored & 169.8 & 62.5 & 1.66 \\
\cmark & Learned & 208.8 & 74.6 & 1.61 \\
\rowcolor[gray]{.92} \cmark & Anchored & \textbf{149.2} & \textbf{56.2} & \textbf{1.37} \\
\bottomrule
\end{tabular}
\end{tabular}\hspace{2em}
\begin{tabular}[t]{@{}c@{}}
(b) Refinement stage\\[3pt]
\begin{tabular}{ccc|cccccc}
\toprule
Fusion & Base guid. & Scene guid. & W$\downarrow$ & WA$\downarrow$ & RTE$\downarrow$ & Jit.$\downarrow$ & FS$\downarrow$ & Rep.$\downarrow$ \\
\midrule
\xmark & \xmark & \xmark & 237.6 & 84.6 & 6.13 & \textbf{5.6} & 6.5 & 5432 \\
\cmark & \xmark & \xmark & 165.0 & \textbf{60.3} & \textbf{1.37} & 5.8 & 7.0 & 25.4 \\
\cmark & \cmark & \xmark & \textbf{160.7} & 60.5 & \textbf{1.37} & 5.8 & \textbf{4.6} & \textbf{21.5} \\
\rowcolor[gray]{.92} \cmark & \cmark & \cmark & 163.4 & 61.8 & \textbf{1.37} & 5.9 & 4.8 & 22.0 \\
\bottomrule
\end{tabular}
\end{tabular}\hspace{2em}
\begin{tabular}[t]{@{}c@{}}
(c) Scene interaction\\[3pt]
\begin{tabular}{lccc}
\toprule
 & Collision$\downarrow$ & Contact$\uparrow$ & Foot dist.$\downarrow$ \\
\midrule
Human3R~\cite{chen2026human3r} & 0.258 & 38.4 & 6.19 \\
Base guidance & 0.237 & 33.4 & 4.89 \\
\quad + collision & \textbf{0.074} & 34.7 & 4.73 \\
\rowcolor[gray]{.92} \quad + contact (\textbf{Ours}) & 0.075 & \textbf{56.5} & \textbf{3.17} \\
\bottomrule
\end{tabular}
\end{tabular}}
\caption{\textbf{Ablation study on EMDB-2.} (a) Reconstruction stage. (b) Refinement stage, with the base guidance (2D keypoint,
foot-sliding and root energies) and the scene guidance (collision and contact energies). (c) Scene interaction of the refined motion
against its own reconstructed scene, with Human3R for reference. W, WA, Jit., Rep.: W-MPJPE, WA-MPJPE, jitter and
reprojection error. Gray rows: Ours-Recon in (a), Ours in (b) and (c).}
\label{tab:ablation}
\end{table*}

We conduct ablation studies on EMDB-2 to validate the core design choices of \method, as summarized in \cref{tab:ablation}.

\myparagraph{Human-anchored scale.} As shown in \cref{tab:ablation}a, anchoring the metric scale of the frozen Pi3X to the bodies of PromptHMR yields a \textbf{50\%} reduction in W-MPJPE without any training (`Anchored' vs.\ `Pi3X'), which already surpasses all human-scene reconstruction methods in \cref{tab:motion}.
In contrast, a UniSH-style scale regressor trained on BEDLAM and BEDLAM2 generalizes poorly to real videos (`Learned' vs.\ `Anchored'), which suggests that the observed bodies constitute a more robust metric reference than a learned estimate.

\myparagraph{Human prompts.} Conditioning Pi3X on the human prompts further reduces the W-MPJPE by 12\% (\cref{tab:ablation}a), which reflects a more accurate placement of the people within the scene.

\myparagraph{Gated fusion.} As shown in \cref{tab:ablation}b, the gated fusion constitutes the most critical component of the refinement stage.
Without it, the root trajectory is obtained by integrating the generated root motion alone, and the resulting drift over the entire video substantially increases the RTE and degrades the image alignment.

\myparagraph{Test-time guidance.} The base guidance (2D keypoint, foot-sliding and root energies of \cref{eq:guidance}) further reduces foot sliding and reprojection error (\cref{tab:ablation}b).
Scene-aware guidance trades a slight increase in W-MPJPE and WA-MPJPE for physical plausibility with respect to the reconstructed local scene $\mathcal{S}_t$ (\cref{tab:ablation}c).
Collision measures scene penetration into the body~\cite{zhang2023egohmr}, whereas Contact and Foot dist.\ measure scene contact for feet that are stationary in the ground truth.
The collision energy reduces collisions by two thirds, and the contact energy substantially increases the contact rate.
Notably, Human3R exhibits more than three times as many collisions under the same protocol, highlighting the importance of explicit scene-aware guidance for physically plausible human-scene interactions.

\section{Conclusion}
\label{sec:conclusion}
We propose \method, a framework for reconstructing consistent humans, scene, and camera in a common metric world frame, producing plausible and image-aligned human motion. By exploiting complementary geometric, human, and motion priors through human-anchored reconstruction and generative motion refinement, \method overcomes their individual limitations without relying heavily on scarce human-scene annotations. Experiments demonstrate substantial improvements in metric scene reconstruction and world-space human motion accuracy. Our framework provides a foundation for understanding human behavior and human-scene interactions in complex real-world environments.

\section*{Acknowledgements}
This work was supported by the European Research Council (ERC) under the European Union's Horizon Europe research and innovation programme (Starting Grant Human3D, grant agreement No.~101220363).
This work was also supported as part of the Swiss AI initiative by a grant from the Swiss National Supercomputing Centre (CSCS) under project ID a0271 on Alps, enabling large-scale training.

\clearpage
\section*{LLM Usage Statement}
The authors used the LLM-based coding assistant Claude Code (Anthropic) in three ways: for the code, to implement and debug parts of the training, inference and evaluation pipelines, the scripts running the released baselines, and the visualization scripts; for the experiments, to launch and monitor training and evaluation runs, and to collect their results into the tables; for the writing, to help refine author-produced text and format the tables.
All ideas, the method and its technical components, and the experimental design are the authors' own. The authors specified each task and reviewed and verified all the code, results and text, for which they take full responsibility.

{
    \small
    \bibliographystyle{ieeenat_fullname}
    \bibliography{main}

\begin{thebibliography}{105}
\providecommand{\natexlab}[1]{#1}
\providecommand{\url}[1]{\texttt{#1}}
\expandafter\ifx\csname urlstyle\endcsname\relax
  \providecommand{\doi}[1]{doi: #1}\else
  \providecommand{\doi}{doi: \begingroup \urlstyle{rm}\Url}\fi

\bibitem[Baradel et~al.(2024)Baradel, Armando, Galaaoui, Brégier, Weinzaepfel,
  Rogez, and Lucas]{baradel2024multihmr}
Fabien Baradel, Matthieu Armando, Salma Galaaoui, Romain Brégier, Philippe
  Weinzaepfel, Grégory Rogez, and Thomas Lucas.
\newblock {Multi-HMR: Multi-Person Whole-Body Human Mesh Recovery in a Single
  Shot}.
\newblock In \emph{Proc. European Conf. on Computer Vision (ECCV)}, 2024.

\bibitem[Black et~al.(2023)Black, Patel, Tesch, and Yang]{black2023bedlam}
Michael~J. Black, Priyanka Patel, Joachim Tesch, and Jinlong Yang.
\newblock {BEDLAM: A Synthetic Dataset of Bodies Exhibiting Detailed Lifelike
  Animated Motion}.
\newblock In \emph{Proc. IEEE/CVF Conf. on Computer Vision and Pattern
  Recognition (CVPR)}, 2023.

\bibitem[Bogo et~al.(2016)Bogo, Kanazawa, Lassner, Gehler, Romero, and
  Black]{bogo2016smplify}
Federica Bogo, Angjoo Kanazawa, Christoph Lassner, Peter~V. Gehler, Javier
  Romero, and Michael~J. Black.
\newblock {Keep it SMPL: Automatic Estimation of 3D Human Pose and Shape from a
  Single Image}.
\newblock In \emph{Proc. European Conf. on Computer Vision (ECCV)}, 2016.

\bibitem[Bright and Zelek(2026)]{bright2026wildhsr}
Jerrin Bright and John Zelek.
\newblock {WildHSR: Metric Feed-Forward 4D People-Scene Reconstruction from a
  3D Foundation Model}.
\newblock \emph{arXiv preprint arXiv:2609.29106}, 2026.

\bibitem[Cai et~al.(2023)Cai, Yin, Zeng, Wei, Sun, Wang, Pang, Mei, Zhang,
  Zhang, Loy, Yang, and Liu]{cai2023smplerx}
Zhongang Cai, Wanqi Yin, Ailing Zeng, Chen Wei, Qingping Sun, Yanjun Wang,
  Hui~En Pang, Haiyi Mei, Mingyuan Zhang, Lei Zhang, Chen~Change Loy, Lei Yang,
  and Ziwei Liu.
\newblock {SMPLer-X: Scaling Up Expressive Human Pose and Shape Estimation}.
\newblock In \emph{Advances in Neural Information Processing Systems
  (NeurIPS)}, 2023.

\bibitem[Carion et~al.(2026)Carion, Gustafson, Hu, Debnath, Hu, Coll-Vinent,
  Ryali, Alwala, Khedr, Huang, Lei, Ma, Guo, Kalla, Marks, Greer, Wang, Sun,
  Rädle, Afouras, Mavroudi, Xu, Wu, Zhou, Momeni, Hazra, Ding, Vaze, Porcher,
  Li, Li, Kamath, Cheng, Dollár, Ravi, Saenko, Zhang, and
  Feichtenhofer]{carion2025sam3}
Nicolas Carion, Laura Gustafson, Yuan-Ting Hu, Shoubhik Debnath, Ronghang Hu,
  Didac~Suris Coll-Vinent, Chaitanya Ryali, Kalyan~Vasudev Alwala, Haitham
  Khedr, Andrew Huang, Jie Lei, Tengyu Ma, Baishan Guo, Arpit Kalla, Markus
  Marks, Joseph Greer, Meng Wang, Peize Sun, Roman Rädle, Triantafyllos
  Afouras, Effrosyni Mavroudi, Katherine Xu, Tsung-Han Wu, Yu Zhou, Liliane
  Momeni, Rishi Hazra, Shuangrui Ding, Sagar Vaze, Francois Porcher, Feng Li,
  Siyuan Li, Aishwarya Kamath, Ho~Kei Cheng, Piotr Dollár, Nikhila Ravi, Kate
  Saenko, Pengchuan Zhang, and Christoph Feichtenhofer.
\newblock {SAM 3: Segment Anything with Concepts}.
\newblock In \emph{Proc. Int. Conf. on Learning Representations (ICLR)}, 2026.

\bibitem[Chang et~al.(2022)Chang, Zhang, Jiang, Liu, and
  Freeman]{chang2022maskgit}
Huiwen Chang, Han Zhang, Lu Jiang, Ce Liu, and William~T. Freeman.
\newblock {MaskGIT: Masked Generative Image Transformer}.
\newblock In \emph{Proc. IEEE/CVF Conf. on Computer Vision and Pattern
  Recognition (CVPR)}, 2022.

\bibitem[Chen et~al.(2026{\natexlab{a}})Chen, Chen, Xiu, Geiger, and
  Chen]{chen2026ttt3r}
Xingyu Chen, Yue Chen, Yuliang Xiu, Andreas Geiger, and Anpei Chen.
\newblock {TTT3R: 3D Reconstruction as Test-Time Training}.
\newblock In \emph{Proc. Int. Conf. on Learning Representations (ICLR)},
  2026{\natexlab{a}}.

\bibitem[Chen et~al.(2026{\natexlab{b}})Chen, Chen, Xue, Chen, Xiu, and
  Pons-Moll]{chen2026human3r}
Yue Chen, Xingyu Chen, Yuxuan Xue, Anpei Chen, Yuliang Xiu, and Gerard
  Pons-Moll.
\newblock {Human3R: Everyone Everywhere All at Once}.
\newblock In \emph{Proc. Int. Conf. on Learning Representations (ICLR)},
  2026{\natexlab{b}}.

\bibitem[Choi et~al.(2025)Choi, Kim, Cha, Kim, Wee, and
  Kim]{choi2024humancalib}
Changwoon Choi, Jeongjun Kim, Geonho Cha, Minkwan Kim, Dongyoon Wee, and
  Young~Min Kim.
\newblock {Humans as a Calibration Pattern: Dynamic 3D Scene Reconstruction
  from Unsynchronized and Uncalibrated Videos}.
\newblock In \emph{Proc. IEEE/CVF Int. Conf. on Computer Vision (ICCV)}, 2025.

\bibitem[Choi et~al.(2021)Choi, Moon, Chang, and Lee]{choi2021tcmr}
Hongsuk Choi, Gyeongsik Moon, Ju~Yong Chang, and Kyoung~Mu Lee.
\newblock {Beyond Static Features for Temporally Consistent 3D Human Pose and
  Shape from a Video}.
\newblock In \emph{Proc. IEEE/CVF Conf. on Computer Vision and Pattern
  Recognition (CVPR)}, 2021.

\bibitem[Dai et~al.(2023)Dai, Lin, Lin, Wen, Xu, Yi, Shen, Ma, and
  Wang]{dai2023sloper4d}
Yudi Dai, Yitai Lin, Xiping Lin, Chenglu Wen, Lan Xu, Hongwei Yi, Siqi Shen,
  Yuexin Ma, and Cheng Wang.
\newblock {SLOPER4D: A Scene-Aware Dataset for Global 4D Human Pose Estimation
  in Urban Environments}.
\newblock In \emph{Proc. IEEE/CVF Conf. on Computer Vision and Pattern
  Recognition (CVPR)}, 2023.

\bibitem[Dwivedi et~al.(2024)Dwivedi, Sun, Patel, Feng, and
  Black]{dwivedi2024tokenhmr}
Sai~Kumar Dwivedi, Yu Sun, Priyanka Patel, Yao Feng, and Michael~J. Black.
\newblock {TokenHMR: Advancing Human Mesh Recovery with a Tokenized Pose
  Representation}.
\newblock In \emph{Proc. IEEE/CVF Conf. on Computer Vision and Pattern
  Recognition (CVPR)}, 2024.

\bibitem[Fiche et~al.(2024)Fiche, Leglaive, Alameda-Pineda, Agudo, and
  Moreno-Noguer]{fiche2024vqhps}
Guénolé Fiche, Simon Leglaive, Xavier Alameda-Pineda, Antonio Agudo, and
  Francesc Moreno-Noguer.
\newblock {VQ-HPS: Human Pose and Shape Estimation in a Vector-Quantized Latent
  Space}.
\newblock In \emph{Proc. European Conf. on Computer Vision (ECCV)}, 2024.

\bibitem[Fiche et~al.(2025)Fiche, Leglaive, Alameda-Pineda, and
  Moreno-Noguer]{fiche2025mega}
Guénolé Fiche, Simon Leglaive, Xavier Alameda-Pineda, and Francesc
  Moreno-Noguer.
\newblock {MEGA: Masked Generative Autoencoder for Human Mesh Recovery}.
\newblock In \emph{Proc. IEEE/CVF Conf. on Computer Vision and Pattern
  Recognition (CVPR)}, 2025.

\bibitem[Fiche et~al.(2026)Fiche, Weinzaepfel, Brégier, and
  Baradel]{fiche2026multihmr2}
Guénolé Fiche, Philippe Weinzaepfel, Romain Brégier, and Fabien Baradel.
\newblock {Multi-HMR 2: Multi-Person Camera-Centric Human Detection, Mesh
  Recovery and Tracking}.
\newblock \emph{arXiv preprint arXiv:2606.14841}, 2026.

\bibitem[Goel et~al.(2023)Goel, Pavlakos, Rajasegaran, Kanazawa, and
  Malik]{goel2023hmr2}
Shubham Goel, Georgios Pavlakos, Jathushan Rajasegaran, Angjoo Kanazawa, and
  Jitendra Malik.
\newblock {Humans in 4D: Reconstructing and Tracking Humans with Transformers}.
\newblock In \emph{Proc. IEEE/CVF Int. Conf. on Computer Vision (ICCV)}, 2023.

\bibitem[Hassan et~al.(2019)Hassan, Choutas, Tzionas, and
  Black]{hassan2019prox}
Mohamed Hassan, Vasileios Choutas, Dimitrios Tzionas, and Michael~J. Black.
\newblock {Resolving 3D Human Pose Ambiguities with 3D Scene Constraints}.
\newblock In \emph{Proc. IEEE/CVF Int. Conf. on Computer Vision (ICCV)}, 2019.

\bibitem[Henning et~al.(2022)Henning, Laidlow, and
  Leutenegger]{henning2022bodyslam}
Dorian Henning, Tristan Laidlow, and Stefan Leutenegger.
\newblock {BodySLAM: Joint Camera Localisation, Mapping, and Human Motion
  Tracking}.
\newblock In \emph{Proc. European Conf. on Computer Vision (ECCV)}, 2022.

\bibitem[Houlsby et~al.(2019)Houlsby, Giurgiu, Jastrzebski, Morrone,
  de~Laroussilhe, Gesmundo, Attariyan, and Gelly]{houlsby2019adapter}
Neil Houlsby, Andrei Giurgiu, Stanislaw Jastrzebski, Bruna Morrone, Quentin de
  Laroussilhe, Andrea Gesmundo, Mona Attariyan, and Sylvain Gelly.
\newblock {Parameter-Efficient Transfer Learning for NLP}.
\newblock In \emph{Proc. Int. Conf. on Machine Learning (ICML)}, 2019.

\bibitem[Hu et~al.(2022)Hu, Shen, Wallis, Allen-Zhu, Li, Wang, Wang, and
  Chen]{hu2022lora}
Edward~J. Hu, Yelong Shen, Phillip Wallis, Zeyuan Allen-Zhu, Yuanzhi Li, Shean
  Wang, Lu Wang, and Weizhu Chen.
\newblock {LoRA: Low-Rank Adaptation of Large Language Models}.
\newblock In \emph{Proc. Int. Conf. on Learning Representations (ICLR)}, 2022.

\bibitem[Hu et~al.(2026)Hu, Ying, Shu, Li, Lu, Zeng, and Li]{hu2026watch}
Zhongyuan Hu, Qijun Ying, Jiazhi Shu, Ronghui Li, Yu Lu, Zijiao Zeng, and Xiu
  Li.
\newblock {WATCH: World-aware Allied Trajectory and pose reConstruction for
  Camera and Human}.
\newblock In \emph{Proc. Pacific Graphics (PG), Conference Papers}, 2026.

\bibitem[Huang et~al.(2022)Huang, Yi, Höschle, Safroshkin, Alexiadis,
  Polikovsky, Scharstein, and Black]{huang2022rich}
Chun-Hao~P. Huang, Hongwei Yi, Markus Höschle, Matvey Safroshkin, Tsvetelina
  Alexiadis, Senya Polikovsky, Daniel Scharstein, and Michael~J. Black.
\newblock {Capturing and Inferring Dense Full-Body Human-Scene Contact}.
\newblock In \emph{Proc. IEEE/CVF Conf. on Computer Vision and Pattern
  Recognition (CVPR)}, 2022.

\bibitem[Jaegle et~al.(2021)Jaegle, Gimeno, Brock, Vinyals, Zisserman, and
  Carreira]{jaegle2021perceiver}
Andrew Jaegle, Felix Gimeno, Andy Brock, Oriol Vinyals, Andrew Zisserman, and
  Joao Carreira.
\newblock {Perceiver: General Perception with Iterative Attention}.
\newblock In \emph{Proc. Int. Conf. on Machine Learning (ICML)}, 2021.

\bibitem[Jang et~al.(2017)Jang, Gu, and Poole]{jang2017gumbel}
Eric Jang, Shixiang Gu, and Ben Poole.
\newblock {Categorical Reparameterization with Gumbel-Softmax}.
\newblock In \emph{Proc. Int. Conf. on Learning Representations (ICLR)}, 2017.

\bibitem[Jang et~al.(2025)Jang, Weinzaepfel, Leroy, Agapito, and
  Revaud]{jang2025pow3r}
Wonbong Jang, Philippe Weinzaepfel, Vincent Leroy, Lourdes Agapito, and Jerome
  Revaud.
\newblock {Pow3R: Empowering Unconstrained 3D Reconstruction with Camera and
  Scene Priors}.
\newblock In \emph{Proc. IEEE/CVF Conf. on Computer Vision and Pattern
  Recognition (CVPR)}, 2025.

\bibitem[Jia et~al.(2022)Jia, Tang, Chen, Cardie, Belongie, Hariharan, and
  Lim]{jia2022vpt}
Menglin Jia, Luming Tang, Bor-Chun Chen, Claire Cardie, Serge~J. Belongie,
  Bharath Hariharan, and Ser-Nam Lim.
\newblock {Visual Prompt Tuning}.
\newblock In \emph{Proc. European Conf. on Computer Vision (ECCV)}, 2022.

\bibitem[Kanazawa et~al.(2018)Kanazawa, Black, Jacobs, and
  Malik]{kanazawa2018hmr}
Angjoo Kanazawa, Michael~J. Black, David~W. Jacobs, and Jitendra Malik.
\newblock {End-to-end Recovery of Human Shape and Pose}.
\newblock In \emph{Proc. IEEE/CVF Conf. on Computer Vision and Pattern
  Recognition (CVPR)}, 2018.

\bibitem[Kanazawa et~al.(2019)Kanazawa, Zhang, Felsen, and
  Malik]{kanazawa2019hmmr}
Angjoo Kanazawa, Jason~Y. Zhang, Panna Felsen, and Jitendra Malik.
\newblock {Learning 3D Human Dynamics from Video}.
\newblock In \emph{Proc. IEEE/CVF Conf. on Computer Vision and Pattern
  Recognition (CVPR)}, 2019.

\bibitem[Kaufmann et~al.(2023)Kaufmann, Song, Guo, Shen, Jiang, Tang,
  Z{\'a}rate, and Hilliges]{kaufmann2023emdb}
Manuel Kaufmann, Jie Song, Chen Guo, Kaiyue Shen, Tianjian Jiang, Chengcheng
  Tang, Juan~Jos{\'e} Z{\'a}rate, and Otmar Hilliges.
\newblock {EMDB: The Electromagnetic Database of Global 3D Human Pose and Shape
  in the Wild}.
\newblock In \emph{Proc. IEEE/CVF Int. Conf. on Computer Vision (ICCV)}, 2023.

\bibitem[Keetha et~al.(2026)Keetha, Müller, Schönberger, Porzi, Zhang,
  Fischer, Knapitsch, Zauss, Weber, Antunes, Luiten, Lopez-Antequera, Bulò,
  Richardt, Ramanan, Scherer, and Kontschieder]{keetha2026mapanything}
Nikhil Keetha, Norman Müller, Johannes Schönberger, Lorenzo Porzi, Yuchen
  Zhang, Tobias Fischer, Arno Knapitsch, Duncan Zauss, Ethan Weber, Nelson
  Antunes, Jonathon Luiten, Manuel Lopez-Antequera, Samuel~Rota Bulò,
  Christian Richardt, Deva Ramanan, Sebastian Scherer, and Peter Kontschieder.
\newblock {MapAnything: Universal Feed-Forward Metric 3D Reconstruction}.
\newblock In \emph{Proc. Int. Conf. on 3D Vision (3DV)}, 2026.

\bibitem[Kim et~al.(2026)Kim, Hwang, Cha, Wee, and Park]{kim2026harmoni}
Sangmin Kim, Minhyuk Hwang, Geonho Cha, Dongyoon Wee, and Jaesik Park.
\newblock {HARMONI: Aligning Human and Scene Priors for Multi-View 4D
  Reconstruction}.
\newblock \emph{arXiv preprint arXiv:2603.12789}, 2026.

\bibitem[Kocabas et~al.(2020)Kocabas, Athanasiou, and Black]{kocabas2020vibe}
Muhammed Kocabas, Nikos Athanasiou, and Michael~J. Black.
\newblock {VIBE: Video Inference for Human Body Pose and Shape Estimation}.
\newblock In \emph{Proc. IEEE/CVF Conf. on Computer Vision and Pattern
  Recognition (CVPR)}, 2020.

\bibitem[Kocabas et~al.(2021)Kocabas, Huang, Hilliges, and
  Black]{kocabas2021pare}
Muhammed Kocabas, Chun-Hao~P. Huang, Otmar Hilliges, and Michael~J. Black.
\newblock {PARE: Part Attention Regressor for 3D Human Body Estimation}.
\newblock In \emph{Proc. IEEE/CVF Int. Conf. on Computer Vision (ICCV)}, 2021.

\bibitem[Kocabas et~al.(2024)Kocabas, Yuan, Molchanov, Guo, Black, Hilliges,
  Kautz, and Iqbal]{kocabas2024pace}
Muhammed Kocabas, Ye Yuan, Pavlo Molchanov, Yunrong Guo, Michael~J. Black,
  Otmar Hilliges, Jan Kautz, and Umar Iqbal.
\newblock {PACE: Human and Camera Motion Estimation from in-the-wild Videos}.
\newblock In \emph{Proc. Int. Conf. on 3D Vision (3DV)}, 2024.

\bibitem[Kolotouros et~al.(2019)Kolotouros, Pavlakos, Black, and
  Daniilidis]{kolotouros2019spin}
Nikos Kolotouros, Georgios Pavlakos, Michael~J. Black, and Kostas Daniilidis.
\newblock {Learning to Reconstruct 3D Human Pose and Shape via Model-fitting in
  the Loop}.
\newblock In \emph{Proc. IEEE/CVF Int. Conf. on Computer Vision (ICCV)}, 2019.

\bibitem[Kolotouros et~al.(2021)Kolotouros, Pavlakos, Jayaraman, and
  Daniilidis]{kolotouros2021prohmr}
Nikos Kolotouros, Georgios Pavlakos, Dinesh Jayaraman, and Kostas Daniilidis.
\newblock {Probabilistic Modeling for Human Mesh Recovery}.
\newblock In \emph{Proc. IEEE/CVF Int. Conf. on Computer Vision (ICCV)}, 2021.

\bibitem[Kwon and Chen(2026)]{kwon2026factorizedhmr}
Patrick Kwon and Chen Chen.
\newblock {FactorizedHMR: A Hybrid Framework for Video Human Mesh Recovery}.
\newblock In \emph{Advances in Neural Information Processing Systems
  (NeurIPS)}, 2026.

\bibitem[Leroy et~al.(2024)Leroy, Cabon, and Revaud]{leroy2024mast3r}
Vincent Leroy, Yohann Cabon, and Jérôme Revaud.
\newblock {Grounding Image Matching in 3D with MASt3R}.
\newblock In \emph{Proc. European Conf. on Computer Vision (ECCV)}, 2024.

\bibitem[Li et~al.(2021)Li, Xu, Chen, Bian, Yang, and Lu]{li2021hybrik}
Jiefeng Li, Chao Xu, Zhicun Chen, Siyuan Bian, Lixin Yang, and Cewu Lu.
\newblock {HybrIK: A Hybrid Analytical-Neural Inverse Kinematics Solution for
  3D Human Pose and Shape Estimation}.
\newblock In \emph{Proc. IEEE/CVF Conf. on Computer Vision and Pattern
  Recognition (CVPR)}, 2021.

\bibitem[Li et~al.(2022{\natexlab{a}})Li, Bian, Xu, Liu, Yu, and Lu]{li2022dnd}
Jiefeng Li, Siyuan Bian, Chao Xu, Gang Liu, Gang Yu, and Cewu Lu.
\newblock {D\&D: Learning Human Dynamics from Dynamic Camera}.
\newblock In \emph{Proc. European Conf. on Computer Vision (ECCV)},
  2022{\natexlab{a}}.

\bibitem[Li et~al.(2024)Li, Yuan, Rempe, Zhang, Molchanov, Lu, Kautz, and
  Iqbal]{li2024coin}
Jiefeng Li, Ye Yuan, Davis Rempe, Haotian Zhang, Pavlo Molchanov, Cewu Lu, Jan
  Kautz, and Umar Iqbal.
\newblock {COIN: Control-Inpainting Diffusion Prior for Human and Camera Motion
  Estimation}.
\newblock In \emph{Proc. European Conf. on Computer Vision (ECCV)}, 2024.

\bibitem[Li et~al.(2025)Li, Cao, Zhang, Rempe, Kautz, Iqbal, and
  Yuan]{li2025genmo}
Jiefeng Li, Jinkun Cao, Haotian Zhang, Davis Rempe, Jan Kautz, Umar Iqbal, and
  Ye Yuan.
\newblock {GENMO: A GENeralist Model for Human MOtion}.
\newblock In \emph{Proc. IEEE/CVF Int. Conf. on Computer Vision (ICCV)}, 2025.

\bibitem[Li et~al.(2026)Li, Li, Zhang, Lu, Zhao, Xue, Liu, Peng, Zhang, Luo,
  Liu, and Guo]{li2026unish}
Mengfei Li, Peng Li, Zheng Zhang, Jiahao Lu, Chengfeng Zhao, Wei Xue, Qifeng
  Liu, Sida Peng, Wenxiao Zhang, Wenhan Luo, Yuan Liu, and Yike Guo.
\newblock {UniSH: Unifying Scene and Human Reconstruction in a Feed-Forward
  Pass}.
\newblock In \emph{Proc. IEEE/CVF Conf. on Computer Vision and Pattern
  Recognition (CVPR)}, 2026.

\bibitem[Li et~al.(2022{\natexlab{b}})Li, Liu, Zhang, Xu, and Yan]{li2022cliff}
Zhihao Li, Jianzhuang Liu, Zhensong Zhang, Songcen Xu, and Youliang Yan.
\newblock {CLIFF: Carrying Location Information in Full Frames into Human Pose
  and Shape Estimation}.
\newblock In \emph{Proc. European Conf. on Computer Vision (ECCV)},
  2022{\natexlab{b}}.

\bibitem[Lin et~al.(2025)Lin, Peng, Chen, Peng, Sun, Liu, Bao, Feng, Zhou, and
  Kang]{lin2025promptda}
Haotong Lin, Sida Peng, Jingxiao Chen, Songyou Peng, Jiaming Sun, Minghuan Liu,
  Hujun Bao, Jiashi Feng, Xiaowei Zhou, and Bingyi Kang.
\newblock {Prompting Depth Anything for 4K Resolution Accurate Metric Depth
  Estimation}.
\newblock In \emph{Proc. IEEE/CVF Conf. on Computer Vision and Pattern
  Recognition (CVPR)}, 2025.

\bibitem[Lin et~al.(2014)Lin, Maire, Belongie, Hays, Perona, Ramanan,
  Doll{\'a}r, and Zitnick]{lin2014coco}
Tsung-Yi Lin, Michael Maire, Serge Belongie, James Hays, Pietro Perona, Deva
  Ramanan, Piotr Doll{\'a}r, and C.~Lawrence Zitnick.
\newblock {Microsoft COCO: Common Objects in Context}.
\newblock In \emph{Proc. European Conf. on Computer Vision (ECCV)}, 2014.

\bibitem[Liu et~al.(2026)Liu, Lin, Wu, and Zhou]{liu2026josh}
Zhizheng Liu, Joe Lin, Wayne Wu, and Bolei Zhou.
\newblock {Joint Optimization for 4D Human-Scene Reconstruction in the Wild}.
\newblock In \emph{Proc. Int. Conf. on Learning Representations (ICLR)}, 2026.

\bibitem[Loper et~al.(2015)Loper, Mahmood, Romero, Pons-Moll, and
  Black]{loper2015smpl}
Matthew Loper, Naureen Mahmood, Javier Romero, Gerard Pons-Moll, and Michael~J.
  Black.
\newblock {SMPL: A Skinned Multi-Person Linear Model}.
\newblock \emph{ACM Trans. on Graphics (TOG)}, 2015.

\bibitem[Lv et~al.(2006)Lv, Zhao, and Nevatia]{lv2006calibration}
Fengjun Lv, Tao Zhao, and Ramakant Nevatia.
\newblock {Camera Calibration from Video of a Walking Human}.
\newblock \emph{IEEE Trans. on Pattern Analysis and Machine Intelligence
  (TPAMI)}, 2006.

\bibitem[Mahmood et~al.(2019)Mahmood, Ghorbani, Troje, Pons-Moll, and
  Black]{mahmood2019amass}
Naureen Mahmood, Nima Ghorbani, Nikolaus~F. Troje, Gerard Pons-Moll, and
  Michael~J. Black.
\newblock {AMASS: Archive of Motion Capture as Surface Shapes}.
\newblock In \emph{Proc. IEEE/CVF Int. Conf. on Computer Vision (ICCV)}, 2019.

\bibitem[Mihajlovic et~al.(2025)Mihajlovic, Zhang, Li, Zhao, Müller, and
  Tang]{mihajlovic2025volumetricsmpl}
Marko Mihajlovic, Siwei Zhang, Gen Li, Kaifeng Zhao, Lea Müller, and Siyu
  Tang.
\newblock {VolumetricSMPL: A Neural Volumetric Body Model for Efficient
  Interactions, Contacts, and Collisions}.
\newblock In \emph{Proc. IEEE/CVF Int. Conf. on Computer Vision (ICCV)}, 2025.

\bibitem[Müller et~al.(2025)Müller, Choi, Zhang, Yi, Malik, and
  Kanazawa]{muller2025hsfm}
Lea Müller, Hongsuk Choi, Anthony Zhang, Brent Yi, Jitendra Malik, and Angjoo
  Kanazawa.
\newblock {Reconstructing People, Places, and Cameras}.
\newblock In \emph{Proc. IEEE/CVF Conf. on Computer Vision and Pattern
  Recognition (CVPR)}, 2025.

\bibitem[Oquab et~al.(2024)Oquab, Darcet, Moutakanni, Vo, Szafraniec, Khalidov,
  Fernandez, Haziza, Massa, El-Nouby, Assran, Ballas, Galuba, Howes, Huang, Li,
  Misra, Rabbat, Sharma, Synnaeve, Xu, Jegou, Mairal, Labatut, Joulin, and
  Bojanowski]{oquab2024dinov2}
Maxime Oquab, Timothée Darcet, Théo Moutakanni, Huy~V. Vo, Marc Szafraniec,
  Vasil Khalidov, Pierre Fernandez, Daniel Haziza, Francisco Massa, Alaaeldin
  El-Nouby, Mido Assran, Nicolas Ballas, Wojciech Galuba, Russell Howes, Po-Yao
  Huang, Shang-Wen Li, Ishan Misra, Michael Rabbat, Vasu Sharma, Gabriel
  Synnaeve, Hu Xu, Hervé Jegou, Julien Mairal, Patrick Labatut, Armand Joulin,
  and Piotr Bojanowski.
\newblock {DINOv2: Learning Robust Visual Features without Supervision}.
\newblock \emph{Transactions on Machine Learning Research (TMLR)}, 2024.

\bibitem[Patel and Black(2025)]{patel2025camerahmr}
Priyanka Patel and Michael~J. Black.
\newblock {CameraHMR: Aligning People with Perspective}.
\newblock In \emph{Proc. Int. Conf. on 3D Vision (3DV)}, 2025.

\bibitem[Pavlakos et~al.(2019)Pavlakos, Choutas, Ghorbani, Bolkart, Osman,
  Tzionas, and Black]{pavlakos2019smplx}
Georgios Pavlakos, Vasileios Choutas, Nima Ghorbani, Timo Bolkart, Ahmed A.~A.
  Osman, Dimitrios Tzionas, and Michael~J. Black.
\newblock {Expressive Body Capture: 3D Hands, Face, and Body from a Single
  Image}.
\newblock In \emph{Proc. IEEE/CVF Conf. on Computer Vision and Pattern
  Recognition (CVPR)}, 2019.

\bibitem[Pavlakos et~al.(2022)Pavlakos, Weber, Tancik, and
  Kanazawa]{pavlakos2022sitcoms}
Georgios Pavlakos, Ethan Weber, Matthew Tancik, and Angjoo Kanazawa.
\newblock {The One Where They Reconstructed 3D Humans and Environments in TV
  Shows}.
\newblock In \emph{Proc. European Conf. on Computer Vision (ECCV)}, 2022.

\bibitem[Qian et~al.(2026)Qian, Zhang, Bhatnagar, Bogo, and Tang]{qian2026moro}
Zhiyin Qian, Siwei Zhang, Bharat~Lal Bhatnagar, Federica Bogo, and Siyu Tang.
\newblock {Masked Modeling for Human Motion Recovery Under Occlusions}.
\newblock In \emph{Proc. Int. Conf. on 3D Vision (3DV)}, 2026.

\bibitem[Rempe et~al.(2021)Rempe, Birdal, Hertzmann, Yang, Sridhar, and
  Guibas]{rempe2021humor}
Davis Rempe, Tolga Birdal, Aaron Hertzmann, Jimei Yang, Srinath Sridhar, and
  Leonidas~J. Guibas.
\newblock {HuMoR: 3D Human Motion Model for Robust Pose Estimation}.
\newblock In \emph{Proc. IEEE/CVF Int. Conf. on Computer Vision (ICCV)}, 2021.

\bibitem[Rojas et~al.(2025)Rojas, Armando, Ghanem, Weinzaepfel, Leroy, and
  Rogez]{rojas2025hamst3r}
Sara Rojas, Matthieu Armando, Bernard Ghanem, Philippe Weinzaepfel, Vincent
  Leroy, and Gregory Rogez.
\newblock {HAMSt3R: Human-Aware Multi-view Stereo 3D Reconstruction}.
\newblock In \emph{Proc. IEEE/CVF Int. Conf. on Computer Vision (ICCV)}, 2025.

\bibitem[Saleem et~al.(2025)Saleem, Pinyoanuntapong, Wang, Xue, Das, and
  Chen]{saleem2025genhmr}
Muhammad~Usama Saleem, Ekkasit Pinyoanuntapong, Pu Wang, Hongfei Xue, Srijan
  Das, and Chen Chen.
\newblock {GenHMR: Generative Human Mesh Recovery}.
\newblock In \emph{Proc. AAAI Conf. on Artificial Intelligence (AAAI)}, 2025.

\bibitem[Shafir et~al.(2024)Shafir, Tevet, Kapon, and
  Bermano]{shafir2024priormdm}
Yoni Shafir, Guy Tevet, Roy Kapon, and Amit~Haim Bermano.
\newblock {Human Motion Diffusion as a Generative Prior}.
\newblock In \emph{Proc. Int. Conf. on Learning Representations (ICLR)}, 2024.

\bibitem[Shen et~al.(2024)Shen, Pi, Xia, Cen, Peng, Hu, Bao, Hu, and
  Zhou]{shen2024gvhmr}
Zehong Shen, Huaijin Pi, Yan Xia, Zhi Cen, Sida Peng, Zechen Hu, Hujun Bao,
  Ruizhen Hu, and Xiaowei Zhou.
\newblock {World-Grounded Human Motion Recovery via Gravity-View Coordinates}.
\newblock In \emph{SIGGRAPH Asia Conference Papers}, 2024.

\bibitem[Shi et~al.(2026)Shi, Feng, Huang, and Liu]{shi2026show}
Boao Shi, Qiao Feng, Yiming Huang, and Lingjie Liu.
\newblock {Scene and Human in One World: Reconstruction in a Feedforward Pass}.
\newblock \emph{arXiv preprint arXiv:2606.27720}, 2026.

\bibitem[Shin et~al.(2024)Shin, Kim, Halilaj, and Black]{shin2024wham}
Soyong Shin, Juyong Kim, Eni Halilaj, and Michael~J. Black.
\newblock {WHAM: Reconstructing World-grounded Humans with Accurate 3D Motion}.
\newblock In \emph{Proc. IEEE/CVF Conf. on Computer Vision and Pattern
  Recognition (CVPR)}, 2024.

\bibitem[Song et~al.(2026)Song, Zhang, Yuan, Lin, Tao, Zhang, and
  Yu]{song2025metrichmsr}
Chentao Song, He Zhang, Haolei Yuan, Haozhe Lin, Jianhua Tao, Hongwen Zhang,
  and Tao Yu.
\newblock {MetricHMSR: Metric Human Mesh and Scene Recovery from Monocular
  Images}.
\newblock In \emph{Proc. IEEE/CVF Conf. on Computer Vision and Pattern
  Recognition (CVPR)}, 2026.

\bibitem[Stathopoulos et~al.(2024)Stathopoulos, Han, and
  Metaxas]{stathopoulos2024scorehmr}
Anastasis Stathopoulos, Ligong Han, and Dimitris~N. Metaxas.
\newblock {Score-Guided Diffusion for 3D Human Recovery}.
\newblock In \emph{Proc. IEEE/CVF Conf. on Computer Vision and Pattern
  Recognition (CVPR)}, 2024.

\bibitem[Su et~al.(2024)Su, Ahmed, Lu, Pan, Bo, and Liu]{su2024roformer}
Jianlin Su, Murtadha Ahmed, Yu Lu, Shengfeng Pan, Wen Bo, and Yunfeng Liu.
\newblock {RoFormer: Enhanced Transformer with Rotary Position Embedding}.
\newblock \emph{Neurocomputing}, 2024.

\bibitem[Sun et~al.(2022)Sun, Liu, Bao, Fu, Mei, and Black]{sun2022bev}
Yu Sun, Wu Liu, Qian Bao, Yili Fu, Tao Mei, and Michael~J. Black.
\newblock {Putting People in their Place: Monocular Regression of 3D People in
  Depth}.
\newblock In \emph{Proc. IEEE/CVF Conf. on Computer Vision and Pattern
  Recognition (CVPR)}, 2022.

\bibitem[Sun et~al.(2023)Sun, Bao, Liu, Mei, and Black]{sun2023trace}
Yu Sun, Qian Bao, Wu Liu, Tao Mei, and Michael~J. Black.
\newblock {TRACE: 5D Temporal Regression of Avatars with Dynamic Cameras in 3D
  Environments}.
\newblock In \emph{Proc. IEEE/CVF Conf. on Computer Vision and Pattern
  Recognition (CVPR)}, 2023.

\bibitem[Sur et~al.(2026)Sur, Tripathi, Athanasiou, Nguyen, Xu, Black, and
  Yao]{sur2026unicon3r}
Tanuj Sur, Shashank Tripathi, Nikos Athanasiou, Ha~Linh Nguyen, Kai Xu,
  Michael~J. Black, and Angela Yao.
\newblock {UniCon3R: Unified Contact-aware 4D Human-Scene Reconstruction from
  Monocular Video}.
\newblock In \emph{Advances in Neural Information Processing Systems
  (NeurIPS)}, 2026.

\bibitem[Sárándi and Pons-Moll(2024)]{sarandi2024nlf}
István Sárándi and Gerard Pons-Moll.
\newblock {Neural Localizer Fields for Continuous 3D Human Pose and Shape
  Estimation}.
\newblock In \emph{Advances in Neural Information Processing Systems
  (NeurIPS)}, 2024.

\bibitem[Teed and Deng(2021)]{teed2021droid}
Zachary Teed and Jia Deng.
\newblock {DROID-SLAM: Deep Visual SLAM for Monocular, Stereo, and RGB-D
  Cameras}.
\newblock In \emph{Advances in Neural Information Processing Systems
  (NeurIPS)}, 2021.

\bibitem[Tesch et~al.(2025)Tesch, Becherini, Achar, Yiannakidis, Kocabas,
  Patel, and Black]{tesch2025bedlam2}
Joachim Tesch, Giorgio Becherini, Prerana Achar, Anastasios Yiannakidis,
  Muhammed Kocabas, Priyanka Patel, and Michael~J. Black.
\newblock {BEDLAM2.0: Synthetic Humans and Cameras in Motion}.
\newblock In \emph{Advances in Neural Information Processing Systems
  (NeurIPS)}, 2025.

\bibitem[Tevet et~al.(2023)Tevet, Raab, Gordon, Shafir, Cohen-Or, and
  Bermano]{tevet2023mdm}
Guy Tevet, Sigal Raab, Brian Gordon, Yonatan Shafir, Daniel Cohen-Or, and
  Amit~Haim Bermano.
\newblock {Human Motion Diffusion Model}.
\newblock In \emph{Proc. Int. Conf. on Learning Representations (ICLR)}, 2023.

\bibitem[Umeyama(1991)]{umeyama1991least}
Shinji Umeyama.
\newblock {Least-Squares Estimation of Transformation Parameters Between Two
  Point Patterns}.
\newblock \emph{IEEE Transactions on Pattern Analysis and Machine
  Intelligence}, 13\penalty0 (4):\penalty0 376--380, 1991.

\bibitem[van~den Oord et~al.(2017)van~den Oord, Vinyals, and
  Kavukcuoglu]{oord2017vqvae}
Aaron van~den Oord, Oriol Vinyals, and Koray Kavukcuoglu.
\newblock {Neural Discrete Representation Learning}.
\newblock In \emph{Advances in Neural Information Processing Systems
  (NeurIPS)}, 2017.

\bibitem[von Marcard et~al.(2018)von Marcard, Henschel, Black, Rosenhahn, and
  Pons-Moll]{vonmarcard2018_3dpw}
Timo von Marcard, Roberto Henschel, Michael~J. Black, Bodo Rosenhahn, and
  Gerard Pons-Moll.
\newblock {Recovering Accurate 3D Human Pose in the Wild Using IMUs and a
  Moving Camera}.
\newblock In \emph{Proc. European Conf. on Computer Vision (ECCV)}, 2018.

\bibitem[Wang et~al.(2025{\natexlab{a}})Wang, Chen, Karaev, Vedaldi, Rupprecht,
  and Novotny]{wang2025vggt}
Jianyuan Wang, Minghao Chen, Nikita Karaev, Andrea Vedaldi, Christian
  Rupprecht, and David Novotny.
\newblock {VGGT: Visual Geometry Grounded Transformer}.
\newblock In \emph{Proc. IEEE/CVF Conf. on Computer Vision and Pattern
  Recognition (CVPR)}, 2025{\natexlab{a}}.

\bibitem[Wang et~al.(2025{\natexlab{b}})Wang, Zhang, Holynski, Efros, and
  Kanazawa]{wang2025cut3r}
Qianqian Wang, Yifei Zhang, Aleksander Holynski, Alexei~A. Efros, and Angjoo
  Kanazawa.
\newblock {Continuous 3D Perception Model with Persistent State}.
\newblock In \emph{Proc. IEEE/CVF Conf. on Computer Vision and Pattern
  Recognition (CVPR)}, 2025{\natexlab{b}}.

\bibitem[Wang et~al.(2024{\natexlab{a}})Wang, Leroy, Cabon, Chidlovskii, and
  Revaud]{wang2024dust3r}
Shuzhe Wang, Vincent Leroy, Yohann Cabon, Boris Chidlovskii, and Jerome Revaud.
\newblock {DUSt3R: Geometric 3D Vision Made Easy}.
\newblock In \emph{Proc. IEEE/CVF Conf. on Computer Vision and Pattern
  Recognition (CVPR)}, 2024{\natexlab{a}}.

\bibitem[Wang et~al.(2020)Wang, Curless, and Seitz]{wang2020probes}
Yifan Wang, Brian~L. Curless, and Steven~M. Seitz.
\newblock {People as Scene Probes}.
\newblock In \emph{Proc. European Conf. on Computer Vision (ECCV)}, 2020.

\bibitem[Wang et~al.(2024{\natexlab{b}})Wang, Wang, Liu, and
  Daniilidis]{wang2024tram}
Yufu Wang, Ziyun Wang, Lingjie Liu, and Kostas Daniilidis.
\newblock {TRAM: Global Trajectory and Motion of 3D Humans from in-the-wild
  Videos}.
\newblock In \emph{Proc. European Conf. on Computer Vision (ECCV)},
  2024{\natexlab{b}}.

\bibitem[Wang et~al.(2025{\natexlab{c}})Wang, Sun, Patel, Daniilidis, Black,
  and Kocabas]{wang2025prompthmr}
Yufu Wang, Yu Sun, Priyanka Patel, Kostas Daniilidis, Michael~J. Black, and
  Muhammed Kocabas.
\newblock {PromptHMR: Promptable Human Mesh Recovery}.
\newblock In \emph{Proc. IEEE/CVF Conf. on Computer Vision and Pattern
  Recognition (CVPR)}, 2025{\natexlab{c}}.

\bibitem[Wang et~al.(2026{\natexlab{a}})Wang, Ng, Shin, Khirodkar, Dong, Su,
  Park, Kitani, Richard, Prada, and Zollhofer]{wang2026duomo}
Yufu Wang, Evonne Ng, Soyong Shin, Rawal Khirodkar, Yuan Dong, Zhaoen Su,
  Jinhyung Park, Kris Kitani, Alexander Richard, Fabian Prada, and Michael
  Zollhofer.
\newblock {DuoMo: Dual Motion Diffusion for World-Space Human Reconstruction}.
\newblock In \emph{Proc. IEEE/CVF Conf. on Computer Vision and Pattern
  Recognition (CVPR)}, 2026{\natexlab{a}}.

\bibitem[Wang et~al.(2026{\natexlab{b}})Wang, Zhou, Zhu, Chang, Zhou, Li, Chen,
  Pang, Shen, and He]{wang2025pi3}
Yifan Wang, Jianjun Zhou, Haoyi Zhu, Wenzheng Chang, Yang Zhou, Zizun Li, Junyi
  Chen, Jiangmiao Pang, Chunhua Shen, and Tong He.
\newblock {$\pi^3$: Permutation-Equivariant Visual Geometry Learning}.
\newblock In \emph{Proc. Int. Conf. on Learning Representations (ICLR)},
  2026{\natexlab{b}}.

\bibitem[Wei et~al.(2026)Wei, Shen, Xia, Pavlakos, Shen, and
  Zhou]{wei2026htdrefine}
Dingkun Wei, Zehong Shen, Yan Xia, Georgios Pavlakos, Yujun Shen, and Xiaowei
  Zhou.
\newblock {Natural Human Motion Recovery by Aligning High-Order Temporal
  Dynamics from Monocular Videos}.
\newblock In \emph{Proc. IEEE/CVF Conf. on Computer Vision and Pattern
  Recognition (CVPR)}, 2026.

\bibitem[Xiong et~al.(2025)Xiong, Yuan, Lu, Zhao, Li, and
  Liu]{xiong2025huprior3r}
Weitao Xiong, Zhiyuan Yuan, Jiahao Lu, Chengfeng Zhao, Peng Li, and Yuan Liu.
\newblock {HuPrior3R: Incorporating Human Priors for Better 3D Dynamic
  Reconstruction from Monocular Videos}.
\newblock \emph{arXiv preprint arXiv:2512.06368}, 2025.

\bibitem[Xu et~al.(2024)Xu, Zhang, Zhang, and Tao]{xu2024vitposepp}
Yufei Xu, Jing Zhang, Qiming Zhang, and Dacheng Tao.
\newblock {ViTPose++: Vision Transformer for Generic Body Pose Estimation}.
\newblock \emph{IEEE Trans. on Pattern Analysis and Machine Intelligence
  (TPAMI)}, 46\penalty0 (2):\penalty0 1212--1230, 2024.

\bibitem[Xue et~al.(2024)Xue, Guo, Zheng, Wang, Jiang, Ho, Kaufmann, Song, and
  Hilliges]{xue2024hsr}
Lixin Xue, Chen Guo, Chengwei Zheng, Fangjinhua Wang, Tianjian Jiang, Hsuan-I
  Ho, Manuel Kaufmann, Jie Song, and Otmar Hilliges.
\newblock {HSR: Holistic 3D Human-Scene Reconstruction from Monocular Videos}.
\newblock In \emph{Proc. European Conf. on Computer Vision (ECCV)}, 2024.

\bibitem[Yang et~al.(2025)Yang, Gu, Nguyen, Tse, and
  Yao]{yang2025checkerboards}
Fengyuan Yang, Kerui Gu, Ha~Linh Nguyen, Tze Ho~Elden Tse, and Angela Yao.
\newblock {Humans as Checkerboards: Calibrating Camera Motion Scale for
  World-Coordinate Human Mesh Recovery}.
\newblock In \emph{Proc. IEEE/CVF Int. Conf. on Computer Vision (ICCV)}, 2025.

\bibitem[Yang et~al.(2026)Yang, Kukreja, Pinkus, Sagar, Fan, Park, Shin, Cao,
  Liu, Ugrinovic, Feiszli, Malik, Dollar, and Kitani]{yang2026sam3dbody}
Xitong Yang, Devansh Kukreja, Don Pinkus, Anushka Sagar, Taosha Fan, Jinhyung
  Park, Soyong Shin, Jinkun Cao, Jiawei Liu, Nicolas Ugrinovic, Matt Feiszli,
  Jitendra Malik, Piotr Dollar, and Kris Kitani.
\newblock {SAM 3D Body: Robust Full-Body Human Mesh Recovery}.
\newblock \emph{arXiv preprint arXiv:2602.15989}, 2026.

\bibitem[Ye et~al.(2023)Ye, Pavlakos, Malik, and Kanazawa]{ye2023slahmr}
Vickie Ye, Georgios Pavlakos, Jitendra Malik, and Angjoo Kanazawa.
\newblock {Decoupling Human and Camera Motion from Videos in the Wild}.
\newblock In \emph{Proc. IEEE/CVF Conf. on Computer Vision and Pattern
  Recognition (CVPR)}, 2023.

\bibitem[Yi et~al.(2022)Yi, Huang, Tzionas, Kocabas, Hassan, Tang, Thies, and
  Black]{yi2022mover}
Hongwei Yi, Chun-Hao~P. Huang, Dimitrios Tzionas, Muhammed Kocabas, Mohamed
  Hassan, Siyu Tang, Justus Thies, and Michael~J. Black.
\newblock {Human-Aware Object Placement for Visual Environment Reconstruction}.
\newblock In \emph{Proc. IEEE/CVF Conf. on Computer Vision and Pattern
  Recognition (CVPR)}, 2022.

\bibitem[Yin et~al.(2024)Yin, Cai, Wang, Wang, Wei, Mei, Xiao, Yang, Sun,
  Yamashita, Liu, and Yang]{yin2024whac}
Wanqi Yin, Zhongang Cai, Ruisi Wang, Fanzhou Wang, Chen Wei, Haiyi Mei, Weiye
  Xiao, Zhitao Yang, Qingping Sun, Atsushi Yamashita, Ziwei Liu, and Lei Yang.
\newblock {WHAC: World-grounded Humans and Cameras}.
\newblock In \emph{Proc. European Conf. on Computer Vision (ECCV)}, 2024.

\bibitem[Yuan et~al.(2022)Yuan, Iqbal, Molchanov, Kitani, and
  Kautz]{yuan2022glamr}
Ye Yuan, Umar Iqbal, Pavlo Molchanov, Kris Kitani, and Jan Kautz.
\newblock {GLAMR: Global Occlusion-Aware Human Mesh Recovery with Dynamic
  Cameras}.
\newblock In \emph{Proc. IEEE/CVF Conf. on Computer Vision and Pattern
  Recognition (CVPR)}, 2022.

\bibitem[Zhang et~al.(2021{\natexlab{a}})Zhang, Tian, Zhou, Ouyang, Liu, Wang,
  and Sun]{zhang2021pymaf}
Hongwen Zhang, Yating Tian, Xinchi Zhou, Wanli Ouyang, Yebin Liu, Limin Wang,
  and Zhenan Sun.
\newblock {PyMAF: 3D Human Pose and Shape Regression with Pyramidal Mesh
  Alignment Feedback Loop}.
\newblock In \emph{Proc. IEEE/CVF Int. Conf. on Computer Vision (ICCV)},
  2021{\natexlab{a}}.

\bibitem[Zhang et~al.(2021{\natexlab{b}})Zhang, Zhang, Bogo, Pollefeys, and
  Tang]{zhang2021lemo}
Siwei Zhang, Yan Zhang, Federica Bogo, Marc Pollefeys, and Siyu Tang.
\newblock {Learning Motion Priors for 4D Human Body Capture in 3D Scenes}.
\newblock In \emph{Proc. IEEE/CVF Int. Conf. on Computer Vision (ICCV)},
  2021{\natexlab{b}}.

\bibitem[Zhang et~al.(2022)Zhang, Ma, Zhang, Qian, Kwon, Pollefeys, Bogo, and
  Tang]{zhang2022egobody}
Siwei Zhang, Qianli Ma, Yan Zhang, Zhiyin Qian, Taein Kwon, Marc Pollefeys,
  Federica Bogo, and Siyu Tang.
\newblock {EgoBody: Human Body Shape and Motion of Interacting People from
  Head-Mounted Devices}.
\newblock In \emph{Proc. European Conf. on Computer Vision (ECCV)}, 2022.

\bibitem[Zhang et~al.(2023)Zhang, Ma, Zhang, Aliakbarian, Cosker, and
  Tang]{zhang2023egohmr}
Siwei Zhang, Qianli Ma, Yan Zhang, Sadegh Aliakbarian, Darren Cosker, and Siyu
  Tang.
\newblock {Probabilistic Human Mesh Recovery in 3D Scenes from Egocentric
  Views}.
\newblock In \emph{Proc. IEEE/CVF Int. Conf. on Computer Vision (ICCV)}, 2023.

\bibitem[Zhang et~al.(2024)Zhang, Bhatnagar, Xu, Winkler, Kadlecek, Tang, and
  Bogo]{zhang2024rohm}
Siwei Zhang, Bharat~Lal Bhatnagar, Yuanlu Xu, Alexander Winkler, Petr Kadlecek,
  Siyu Tang, and Federica Bogo.
\newblock {RoHM: Robust Human Motion Reconstruction via Diffusion}.
\newblock In \emph{Proc. IEEE/CVF Conf. on Computer Vision and Pattern
  Recognition (CVPR)}, 2024.

\bibitem[Zhang et~al.(2025)Zhang, Kaufmann, Xue, Song, and
  Oswald]{zhang2025odhsr}
Zetong Zhang, Manuel Kaufmann, Lixin Xue, Jie Song, and Martin~R. Oswald.
\newblock {ODHSR: Online Dense 3D Reconstruction of Humans and Scenes from
  Monocular Videos}.
\newblock In \emph{Proc. IEEE/CVF Conf. on Computer Vision and Pattern
  Recognition (CVPR)}, 2025.

\bibitem[Zhao et~al.(2026)Zhao, Zheng, Wang, Yang, Wen, and
  Jeni]{zhao2026onlinehmr}
Yiwen Zhao, Ce Zheng, Yufu Wang, Hsueh-Han~Daniel Yang, Liting Wen, and
  Laszlo~A. Jeni.
\newblock {OnlineHMR: Video-based Online World-Grounded Human Mesh Recovery}.
\newblock In \emph{Proc. IEEE/CVF Conf. on Computer Vision and Pattern
  Recognition (CVPR)}, 2026.

\bibitem[Zhu et~al.(2020)Zhu, Yang, Hold-Geoffroy, Perazzi, Eisenmann,
  Sunkavalli, and Chandraker]{zhu2020metrology}
Rui Zhu, Xingyi Yang, Yannick Hold-Geoffroy, Federico Perazzi, Jonathan
  Eisenmann, Kalyan Sunkavalli, and Manmohan Chandraker.
\newblock {Single View Metrology in the Wild}.
\newblock In \emph{Proc. European Conf. on Computer Vision (ECCV)}, 2020.

\bibitem[Zhu et~al.(2023)Zhu, Ma, Liu, Liu, Wu, and Wang]{zhu2023motionbert}
Wentao Zhu, Xiaoxuan Ma, Zhaoyang Liu, Libin Liu, Wayne Wu, and Yizhou Wang.
\newblock {MotionBERT: A Unified Perspective on Learning Human Motion
  Representations}.
\newblock In \emph{Proc. IEEE/CVF Int. Conf. on Computer Vision (ICCV)}, 2023.

\end{thebibliography}
}

\clearpage
\setcounter{section}{0}
\setcounter{figure}{0}
\setcounter{table}{0}
\setcounter{equation}{0}
\renewcommand{\thesection}{\Alph{section}}
\renewcommand{\thetable}{S\arabic{table}}
\renewcommand{\thefigure}{S\arabic{figure}}
\renewcommand{\theequation}{S\arabic{equation}}
\renewcommand{\theHsection}{supp.\Alph{section}}
\renewcommand{\theHtable}{supp.\arabic{table}}
\renewcommand{\theHfigure}{supp.\arabic{figure}}
\renewcommand{\theHequation}{supp.\arabic{equation}}
\maketitlesupplementary

This supplementary material details the reconstruction stage (\cref{s:recon}), the refinement stage (\cref{s:refine}) and the evaluation (\cref{s:eval}), followed by additional results (\cref{s:results}), the run time (\cref{s:runtime}) and the limitations (\cref{s:limits}).
Since our task is video-based, we present additional qualitative results as videos on the project page rather than in figures, together with an interactive viewer for inspecting our results in 3D.

\section{Reconstruction Stage}\label{s:recon}

\subsection{Training}\label{s:recon_train}

\myparagraph{Data.}
We train the prompt generator $\phi_{\text{prompt}}$ and the layer embeddings $\mathbf{e}_l$ on windows of 60 consecutive frames from BEDLAM~\cite{black2023bedlam} and BEDLAM2~\cite{tesch2025bedlam2}.
Scenes rendered with HDRI backgrounds are excluded, since their background depth does not correspond to the rendered image.
To support known intrinsics at test time, Pi3X~\cite{wang2025pi3} receives the ground-truth intrinsics for 15\,\% of the training frames.
We train for 4k steps with AdamW and a batch size of 16.

\myparagraph{Loss.}
We adopt the training loss of Pi3X,
\begin{equation}
\mathcal{L}_{\mathrm{rec}}=\mathcal{L}_{\mathrm{pts}}+\mathcal{L}_{\mathrm{n}}+\mathcal{L}_{\mathrm{ray}}+\lambda_{\mathbf{t}}\mathcal{L}_{\mathbf{t}}+\lambda_{\mathbf{R}}\mathcal{L}_{\mathbf{R}},
\label{eq:s_rec}
\end{equation}
where $\mathcal{L}_{\mathrm{pts}}=\sum_{\mathbf{x}}\frac{1}{z(\mathbf{x})}\|s^*\tilde{\mathbf{X}}_t(\mathbf{x})-\mathbf{X}_t(\mathbf{x})\|_1$ is the depth-weighted point error after the closed-form optimal scale $s^*$, $\mathcal{L}_{\mathrm{n}}$ the error of the surface normals, $\mathcal{L}_{\mathrm{ray}}$ the $\ell_1$ error of the ray directions, and $\mathcal{L}_{\mathbf{t}}$ and $\mathcal{L}_{\mathbf{R}}$ the Huber translation and the angular rotation errors of all relative camera poses, with $\lambda_{\mathbf{t}}=10$ and $\lambda_{\mathbf{R}}=0.1$.

\subsection{Inference}\label{s:recon_infer}

\myparagraph{Human-anchored scale.}
Each person $n$ visible in frame $t$ of window $w$ provides the scale estimate $s^n_t$ of \cref{sec:prompted_recon}, whose logarithm is the median log ratio between the depth $z^n_t$ of the rendered PromptHMR~\cite{wang2025prompthmr} body and the depth $\tilde z^w_t$ of the Pi3X point map.
The pixel set $\mathcal{X}^n_t$ is the intersection of the SAM~3~\cite{carion2025sam3} mask of the person with the visible surface of the rendered body, which excludes body parts occluded by the scene or by other people.
Both regions are eroded to discard boundary pixels, where the depths of person and background mix, and a mask is paired with a body only if their intersection over union exceeds 0.3.
To reject outliers, such as estimates from wrongly paired masks, the window scale $\log s_w$ is the median of the estimates $\log s^n_t$ within the interval of width 0.1 that contains the most estimates.
A window with fewer than five estimates in this interval is treated as a window without visible people and adopts the scale of the nearest anchored window, propagated through the relative scales of the overlaps in between.

\myparagraph{Rigid stitching.}
We process a video in windows of 60 frames that overlap by 15 frames.
Each scaled window is registered to its predecessor by a robust rigid fit to the confident points of the overlapping frames.
Specifically, we solve for the least-squares rigid transformation in closed form~\cite{umeyama1991least}, reject correspondences whose residual exceeds 1.25 times the median residual, and refit, repeated for two rounds.
This trimming suppresses dynamic objects and erroneous depth in the overlap.
To avoid discontinuities at the window boundaries, we blend the two windows across the overlap with linearly increasing weights, using spherical linear interpolation for the camera rotations and linear interpolation for the camera translations, focal lengths and point maps.

\subsection{Learned Scale Variant}\label{s:recon_learned}

For the `Learned' variant in \cref{tab:ablation}a, we replace the human-anchored scale by a learned scale head following UniSH~\cite{li2026unish}, trained jointly with the human prompts.
The head first fuses each person with the scene: the PromptHMR token $\mathbf{h}^n_t$ cross-attends to the output scene tokens of Pi3X in the same frame through two attention layers, with a 2D rotary position at the center of its box.
A learned scale token then cross-attends to the fused person tokens of the window and to the Pi3X scale, and regresses a multiplicative correction to this scale.
The output layer is initialized to zero, so that training starts from the predicted Pi3X scale, and the head is supervised by the $\ell_1$ error of the logarithm of the corrected scale with respect to the ground truth, weighted by 10.

\section{Refinement Stage}\label{s:refine}

\subsection{Architecture}\label{s:refine_arch}

\myparagraph{Pose tokenizer.}
Following MoRo~\cite{qian2026moro}, the pose tokenizer encodes the local body pose $\boldsymbol{\theta}_t$, \ie, the relative rotations of the 21 SMPL-X body joints, into 64 discrete tokens $\mathbf{Z}_t$ using a VQ-VAE with a Perceiver-style~\cite{jaegle2021perceiver} encoder.
The encoder processes one token per joint with two transformer layers, after which 64 learned latent queries aggregate the joint features through cross-attention.
Two further transformer layers refine the latents, each of which is then quantized with a codebook of 2048 entries.
The decoder adopts a symmetric architecture and reconstructs the body pose from the quantized tokens.

\myparagraph{Motion encoder and decoder.}
The motion encoder and the decoder adopt the dual-stream spatio-temporal transformer of MoRo~\cite{qian2026moro,zhu2023motionbert} with 4 blocks of width 1024.
The encoder input of each frame comprises its pose tokens and a trajectory token embedding the root motion $\boldsymbol{\tau}_t$.
The temporal attention employs rotary position embeddings~\cite{su2024roformer}, is restricted to $\pm60$ frames, and excludes frames in which the person is not observed.
The decoder is conditioned on three tokens per frame, namely linear projections of the two halves of $\mathbf{h}_t$ and a joint embedding of $\boldsymbol{\theta}_t$ and $\boldsymbol{\tau}^{\mathrm{obs}}_t$, and is augmented with two learned register tokens per frame, whose outputs provide the fusion feature $\mathbf{f}_t$ and the foot-contact probabilities $p_{t,f}$, respectively.
To suppress jitter between independently predicted tokens, a learned smoother adds the residual of three temporal convolutions to the embeddings of the predicted codes before the tokenizer decodes them into body poses.

\myparagraph{Gated fusion.}
The three gates $\alpha^{\mathrm{rot}}_t$, $\alpha^{\parallel}_t$ and $\alpha^{\perp}_t$ of \cref{eq:fusion} are predicted by a two-layer MLP with a sigmoid output.
Besides the decoder feature $\mathbf{f}_t$, the MLP is conditioned on the discrepancy between the generated and the observed root, namely their relative rotation angle and the norm and the absolute components of the translation residual $\mathbf{t}^{\mathrm{obs}}_t-\hat{\mathbf{t}}_t$.
All gates are set to one at the first observation of a person and whenever the person re-enters the view, so that the fusion restarts from the observed root.

\subsection{Training}\label{s:refine_train}

\myparagraph{Schedule.}
Following MoRo, we train the model in three phases that progress from single frames to 60-frame windows, all optimized with AdamW.
The per-frame phase trains the encoder and the decoder for 9.6k steps with a batch size of 1024 on single frames of BEDLAM, BEDLAM2 and EgoBody~\cite{zhang2022egobody}, interleaved with steps that train only the encoder on AMASS~\cite{mahmood2019amass}.
The motion phase trains only the encoder for 30k steps on 60-frame windows of AMASS, with the perturbed ground-truth root motion as input.
The joint phase trains the full model for 20k steps with a batch size of 16 on 60-frame windows of BEDLAM, BEDLAM2, EgoBody and AMASS.
The camera trajectories of the video data are precomputed by the frozen reconstruction stage on entire training videos, so that they are stitched as at test time.

\myparagraph{Masked token prediction.}
Following MoRo, the model is trained by masked token prediction: at each step, a masking ratio is sampled from a cosine schedule, and the model learns to recover the masked pose tokens.
On AMASS, the masked tokens are sampled uniformly over the window, at the same positions in every frame, or over all positions of a contiguous span of frames, with probabilities of 0.5, 0.25 and 0.25, respectively.
Since iterative decoding at test time conditions the model on its own predictions, half of the training steps on video data additionally employ self-conditioning, in which a first forward pass without gradients predicts all tokens and a second pass receives these predictions as input, with the least confident ones re-masked according to the schedule.

\begin{figure}[t]
\centering
\includegraphics[width=\columnwidth]{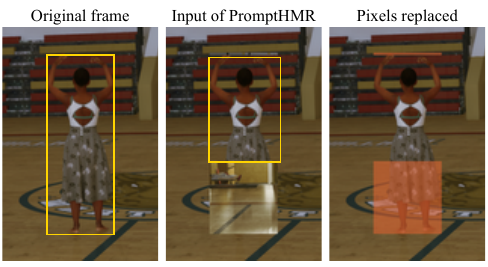}
\caption{\textbf{Synthetic occlusion augmentation} on a BEDLAM frame. Left: original frame and bounding box. Middle: input of PromptHMR, in which the person is replaced by background except for the body above the knees, and the bounding box is reduced to this region. Right: replaced pixels (orange).}
\label{fig:s_occ}
\end{figure}

\myparagraph{Occlusion augmentation.}
To learn to infer hidden body parts, we retain occluded and truncated people in the training data and additionally synthesize occlusions for each person with a probability of 0.5 (\cref{fig:s_occ}).
Following the cropping modes of MoRo, a synthetic occlusion preserves one body region and replaces the rest of the person with background from the same frame, over a contiguous span of 20 to 100\,\% of the frames in which the person is fully visible.
The augmentation is applied only to the input of PromptHMR, since the replaced pixels lack consistent depth for Pi3X.

\myparagraph{Fusion warm start.}
At test time, the recursive fusion converges within a few frames to a steady state with a small but consistent offset from the observed root, which training windows initialized at the observed root never reach.
We therefore initialize the fusion of each training window at the fixed point of \cref{eq:fusion}, \ie, at an offset of $\bar{\mathbf{d}}\,(1-\bar{\alpha})/\bar{\alpha}$ from the first observed root, which is applied separately to each of the three fused components with the mean $\bar{\alpha}$ of the respective gate.
The mean gates and the mean per-frame drift $\bar{\mathbf{d}}$ of the generated root motion are estimated in a first forward pass without gradients.

\myparagraph{Loss.}
The joint phase minimizes
\begin{equation}
\begin{aligned}
\mathcal{L}={}&\lambda_{\mathrm{ce}}\mathcal{L}_{\mathrm{ce}}+\lambda_{\boldsymbol{\theta}}\mathcal{L}_{\boldsymbol{\theta}}+\lambda_{\mathbf{J}}\mathcal{L}_{\mathbf{J}}+\lambda_{\boldsymbol{\tau}}\mathcal{L}_{\boldsymbol{\tau}}+\lambda_{\mathrm{proj}}\mathcal{L}_{\mathrm{proj}}+\lambda_{\mathrm{c}}\mathcal{L}_{\mathrm{c}}\\
&+\textstyle\sum_{s\in\{\mathrm{gen},\mathrm{fused}\}}\big(\lambda_{\mathbf{W}}\mathcal{L}^s_{\mathbf{W}}+\lambda_{\mathbf{V}}\mathcal{L}^s_{\mathbf{V}}+\lambda_{\mathrm{foot}}\mathcal{L}^s_{\mathrm{foot}}\big),
\end{aligned}
\label{eq:s_loss}
\end{equation}
where $\mathcal{L}_{\mathrm{ce}}$ denotes the cross-entropy loss on the pose tokens, $\mathcal{L}_{\boldsymbol{\theta}}$ the error of the decoded joint rotations, $\mathcal{L}_{\mathbf{J}}$ the error of the root-relative joint positions, and $\mathcal{L}_{\boldsymbol{\tau}}$ the Huber loss on the normalized root motion.
The terms $\mathcal{L}^s_{\mathbf{W}}$ and $\mathcal{L}^s_{\mathbf{V}}$ supervise the world-frame joint positions and velocities, computed from either the integrated generated root motion ($s=\mathrm{gen}$) or the fused root trajectory ($s=\mathrm{fused}$), and $\mathcal{L}^s_{\mathrm{foot}}$ penalizes the foot velocity in frames with ground-truth contact.
Moreover, $\mathcal{L}_{\mathrm{proj}}$ is the reprojection error of the fused joints under the predicted camera intrinsics, which encourages image alignment, and $\mathcal{L}_{\mathrm{c}}$ the binary cross-entropy of the foot contacts, which are labeled as positive where the ground-truth ankle or foot joint moves slower than 0.15\,m/s.
We set $\lambda_{\mathrm{ce}}=\lambda_{\boldsymbol{\theta}}=\lambda_{\boldsymbol{\tau}}=\lambda_{\mathrm{foot}}=1$, $\lambda_{\mathbf{J}}=10$, $\lambda_{\mathrm{proj}}=5$, $\lambda_{\mathrm{c}}=0.1$, $\lambda_{\mathbf{W}}=0.1$ and $\lambda_{\mathbf{V}}=2$.
The gradients of the geometric losses are propagated to the token logits through the straight-through Gumbel-softmax estimator~\cite{jang2017gumbel}, whose temperature is annealed from 1.0 to 0.01.
The per-frame and motion phases apply only the terms that are applicable to them.

\subsection{Inference}\label{s:refine_infer}

Since the temporal attention depends only on relative positions within a fixed range, the refinement stage generalizes to windows much longer than the 60-frame training windows.
As the reconstruction already resides in a common metric frame, we process windows of 500 frames with an overlap of 120 frames and join consecutive windows at the midpoint of each overlap.
Each window is decoded iteratively over five decoding steps, in which the masked pose tokens are predicted greedily as the most probable codebook entries and the least confident predictions are re-masked according to a cosine schedule.
\subsection{Test-Time Guidance}\label{s:guide}

\myparagraph{Optimization.}
At each decoding step, we minimize the energy of \cref{eq:guidance} for 20 iterations with AdamW, using learning rates of 0.06 for the token logits and 0.01 for the root motion, and a Gumbel-softmax temperature of 1.

\myparagraph{Image and motion energies.}
The 2D keypoint energy aligns the projected keypoints $\pi(\mathbf{P}_{t,j})$ with the keypoints $\mathbf{k}_{t,j}$ detected by ViTPose++-H~\cite{xu2024vitposepp} within the person boxes,
\begin{equation}
E_{\mathrm{2D}}=\frac{1}{T}\sum_t\sum_{j}c_{t,j}^2\,\frac{\|\pi(\mathbf{P}_{t,j})-\mathbf{k}_{t,j}\|_1}{b_t},
\end{equation}
where $c_{t,j}$ is the detection confidence and $b_t$ the diagonal of the box around the detected keypoints.
Consistent with the keypoint definition of the detector, the COCO~\cite{lin2014coco} keypoints $\mathbf{P}_{t,j}$ are regressed from the SMPL-X mesh.
We use 10 of the 12 COCO body keypoints, excluding the hips, and only detections with a confidence above 0.3.
The foot-sliding energy penalizes the velocity of the ankle and foot joints above $v_0=0.15$\,m/s, weighted by the predicted contact probability $p_{t,f}$,
\begin{equation}
E_{\mathrm{slide}}=\frac{1}{T}\sum_{t,f}p_{t,f}\max\big(0,\|\dot{\mathbf{J}}_{t,f}\|-v_0\big).
\end{equation}
The root energy $E_{\mathrm{root}}$ is the mean squared difference between the guided root motion and the prediction of the decoder at the current step.

\myparagraph{Scene energies.}
The local scene $\mathcal{S}_t$ merges the point maps of every tenth frame within $\pm30$ frames of $t$, which recovers surfaces that the person occludes in a single frame, such as the floor beneath the feet.
We discard low-confidence points, points at depth discontinuities and points on the person masks, and downsample the remaining points on a voxel grid of size $v=2$\,cm.
Following EgoHMR~\cite{zhang2023egohmr}, the collision energy penalizes scene points inside the body,
\begin{equation}
E_{\mathrm{col}}=\frac{v^2}{T}\sum_t\sum_{\mathbf{x}\in\mathcal{S}_t}\max\big(0,\,-\psi_t(\mathbf{x})-\delta\big),
\end{equation}
where $\psi_t$ is the signed distance to the body given by VolumetricSMPL~\cite{mihajlovic2025volumetricsmpl}, negative inside, and $\delta=1$\,cm tolerates the noise of the reconstructed surfaces.
The contact energy draws the soles toward the scene wherever the decoder predicts contact,
\begin{equation}
E_{\mathrm{con}}=\frac{1}{|\mathcal{C}|}\sum_{(t,f)\in\mathcal{C}}\frac{1}{|\mathcal{V}_f|}\sum_{\mathbf{u}\in\mathcal{V}_f}\max\big(0,\,d(\mathbf{u},\mathcal{S}_t)-\delta\big),
\end{equation}
where $\mathcal{C}$ contains the frames and feet with a contact probability above 0.5, $\mathcal{V}_f$ the 48 sole points of foot $f$, and $d$ the distance to the nearest scene point within 30\,cm.

\myparagraph{Weights.}
We set $\lambda_{\mathrm{2D}}=10$, $\lambda_{\mathrm{slide}}=1$, $\lambda_{\mathrm{root}}=1$, $\lambda_{\mathrm{col}}=1000$ and $\lambda_{\mathrm{con}}=3$.
The contact energy requires the floor beneath a foot to be observed in neighboring frames, which holds primarily for people who move across visible ground.
We therefore apply $E_{\mathrm{con}}$ on EMDB-2 and omit it on RICH and EgoBody-Occ, in which people remain largely stationary.

\section{Evaluation Details}\label{s:eval}

\begin{table*}[t]
\centering
\caption{\textbf{Camera-space predictions} of the baselines on EMDB-2 and RICH, lifted to the world frame with the camera that each method receives. GT input: whether the method receives the ground-truth camera intrinsics (Int.) or extrinsics (Ext.), with (\cmark) on RICH only. MoRo, which assumes a static camera, is evaluated on RICH only. Units as in \cref{tab:motion}. Best in \textbf{bold}, second best \underline{underlined}.}
\label{tab:s_cam}
\setlength{\tabcolsep}{3pt}
\resizebox{\textwidth}{!}{%
\begin{tabular}{lcc|ccccccc|ccccccc}
\toprule
 & \multicolumn{2}{c|}{GT input} & \multicolumn{7}{c|}{EMDB-2} & \multicolumn{7}{c}{RICH} \\
Method & Int. & Ext. & W-MPJPE$\downarrow$ & WA-MPJPE$\downarrow$ & RTE$\downarrow$ & Jitter$\downarrow$ & FS$\downarrow$ & Reproj.$\downarrow$ & PCK$\uparrow$ & W-MPJPE$\downarrow$ & WA-MPJPE$\downarrow$ & RTE$\downarrow$ & Jitter$\downarrow$ & FS$\downarrow$ & Reproj.$\downarrow$ & PCK$\uparrow$ \\
\midrule
WHAM~\cite{shin2024wham} & \xmark & \cmark & 399.2 & 132.2 & 1.9 & 90.2 & 23.2 & 27.6 & 89.7 & 282.7 & 154.0 & 4.8 & 320.6 & 42.7 & 32.3 & 79.3 \\
GVHMR~\cite{shen2024gvhmr} & (\cmark) & \cmark & 384.0 & 123.8 & 2.0 & 62.7 & 18.2 & \underline{21.6} & \underline{94.9} & 141.4 & 86.6 & 2.4 & 83.9 & 14.6 & \underline{25.9} & \underline{87.0} \\
GEM~\cite{li2025genmo} & (\cmark) & \cmark & 244.3 & 83.1 & \textbf{1.1} & 55.7 & 13.3 & \textbf{20.5} & \textbf{95.6} & 142.5 & 90.4 & 2.1 & 99.5 & 16.7 & 26.0 & 86.6 \\
DuoMo~\cite{wang2026duomo} & \cmark & (\cmark) & \underline{181.7} & \underline{68.6} & \underline{1.4} & \underline{48.8} & \underline{9.7} & 23.5 & \underline{94.9} & \textbf{81.8} & \textbf{54.5} & \underline{1.2} & 39.3 & 7.2 & \textbf{22.3} & \textbf{90.5} \\
MoRo~\cite{qian2026moro} & \cmark & \cmark & -- & -- & -- & -- & -- & -- & -- & 101.3 & 62.4 & 1.5 & \underline{6.0} & \underline{4.9} & 31.7 & 79.5 \\
\midrule
\rowcolor[gray]{.92} \textbf{Ours} & \xmark & \xmark & \textbf{163.4} & \textbf{61.8} & \underline{1.4} & \textbf{5.9} & \textbf{4.8} & 22.0 & 94.3 & \underline{92.0} & \underline{59.5} & \textbf{1.1} & \textbf{3.9} & \textbf{4.1} & 26.2 & 85.6 \\
\bottomrule
\end{tabular}}
\end{table*}

\subsection{Metrics}\label{s:eval_metrics}

\myparagraph{Scene reconstruction.}
We compare the predicted depth $\hat{d}$ with the ground-truth depth $d$ by the absolute relative error, $\mathrm{AbsRel}=|\hat{d}-d|/d$, averaged over all valid pixels, and by the accuracy $\delta_{1.25}$, the percentage of pixels with $\max(\hat{d}/d,\,d/\hat{d})<1.25$.
The human depth is evaluated on the ground-truth person pixels inside the SAM~3 mask of the subject, which is eroded to exclude boundary pixels, where the depths of person and background mix.

\myparagraph{Human motion reconstruction.}
Following WHAM~\cite{shin2024wham}, we split each sequence into segments of 100 frames and evaluate a shorter final segment separately.
W-MPJPE and WA-MPJPE are the mean world-space joint position errors after aligning each segment to the ground truth on its first two frames and on all frames, respectively.
RTE is the error of the root translation after a rigid alignment of the entire trajectory, normalized by the total displacement of the ground-truth root.
Jitter measures the smoothness of the motion as the mean magnitude of the third temporal derivative of the joint positions.
Foot sliding (FS) is the mean per-frame displacement of the heel and toe vertices in the frames in which their ground-truth displacement is below 1\,cm, \ie, in which the foot is static.
In the reprojection error and the PCK, joints that project behind the camera are excluded and counted as misses, respectively.

\myparagraph{Scene interaction.}
Following EgoHMR~\cite{zhang2023egohmr}, we evaluate the interaction with the local scene of \cref{s:guide}, cropped to a cube of 2\,m around the body.
The collision is the percentage of scene points that lie more than 1\,cm inside the body according to VolumetricSMPL.
The contact is evaluated on static feet, \ie, feet whose ground-truth ankle or foot joint moves slower than 0.15\,m/s, as the percentage of these feet whose sole lies within 2\,cm of the scene, together with the mean distance between sole and scene.

\subsection{Baselines}\label{s:eval_baselines}

\myparagraph{Camera inputs.}
We evaluate each baseline in the setting of its own protocol, including the ground-truth camera information it uses (\cref{tab:motion}).
WHAM, GVHMR~\cite{shen2024gvhmr}, PromptHMR-Vid~\cite{wang2025prompthmr} and GEM~\cite{li2025genmo} receive the ground-truth camera poses and either estimate the focal length or derive it from the image size.
TRAM~\cite{wang2024tram} and DuoMo~\cite{wang2026duomo} receive the ground-truth intrinsics, and estimate the camera poses with the SLAM pipeline of TRAM.
On RICH, GVHMR and GEM additionally receive the ground-truth intrinsics, and TRAM and DuoMo the static ground-truth camera pose.
The joint human-scene reconstruction methods and \method estimate all camera parameters, yet \method achieves a lower W-MPJPE and WA-MPJPE on EMDB-2 than every baseline with ground-truth camera information.

\myparagraph{Image alignment.}
WHAM, GVHMR, GEM and DuoMo predict separate camera-space and world-space motions, and \cref{tab:motion} reports the world-space motion.
For the reprojection error and the PCK, we project the world-space motion of GEM and DuoMo through the camera that each method uses.
WHAM and GVHMR provide no camera for their world-space motion, which we therefore project after a rigid alignment to their camera-space motion, following MoRo~\cite{qian2026moro}.

\myparagraph{Reproduction.}
For SHOW~\cite{shi2026show}, UniCon3R~\cite{sur2026unicon3r}, HARMONI~\cite{kim2026harmoni} and UniSH~\cite{li2026unish}, \cref{tab:motion} reports the published results, since their code is either not released or does not reproduce the published evaluation.
For the optimization-based JOSH~\cite{liu2026josh}, \cref{tab:motion} reports the published results on EMDB-2 only, since it evaluates on a different set of RICH sequences.
We run all other baselines with their released code and score their predictions with our evaluation script.

\section{Additional Results}\label{s:results}

\begin{table*}[t]
\centering
\caption{\textbf{Comparison with baselines retrained on additional BEDLAM2 data} (+B2) on EMDB-2 and RICH, evaluated as in \cref{tab:motion}. Best in \textbf{bold}, second best \underline{underlined}.}
\label{tab:s_b2}
\setlength{\tabcolsep}{3pt}
\resizebox{\textwidth}{!}{%
\begin{tabular}{l|ccccccc|ccccccc}
\toprule
 & \multicolumn{7}{c|}{EMDB-2} & \multicolumn{7}{c}{RICH} \\
Method & W-MPJPE$\downarrow$ & WA-MPJPE$\downarrow$ & RTE$\downarrow$ & Jitter$\downarrow$ & FS$\downarrow$ & Reproj.$\downarrow$ & PCK$\uparrow$ & W-MPJPE$\downarrow$ & WA-MPJPE$\downarrow$ & RTE$\downarrow$ & Jitter$\downarrow$ & FS$\downarrow$ & Reproj.$\downarrow$ & PCK$\uparrow$ \\
\midrule
Human3R~\cite{chen2026human3r} +B2 & 228.4 & 96.0 & 1.6 & 274.8 & 35.6 & \underline{34.4} & \underline{82.3} & 202.4 & 115.4 & 3.5 & 244.1 & 36.0 & 44.8 & 63.6 \\
GVHMR~\cite{shen2024gvhmr} +B2 & 273.1 & 109.7 & 1.7 & 14.6 & \underline{3.4} & 1049 & 0.9 & 121.3 & 75.8 & 2.3 & \underline{11.3} & \underline{2.6} & 88.0 & 34.8 \\
DuoMo~\cite{wang2026duomo} +B2 & \underline{171.5} & \underline{67.3} & \textbf{1.2} & \underline{7.0} & \textbf{3.2} & 754 & 11.5 & \textbf{82.2} & \textbf{55.3} & \underline{1.4} & \textbf{3.9} & \textbf{2.5} & \underline{42.1} & \underline{72.2} \\
\midrule
\rowcolor[gray]{.92} \textbf{Ours} & \textbf{163.4} & \textbf{61.8} & \underline{1.4} & \textbf{5.9} & 4.8 & \textbf{22.0} & \textbf{94.3} & \underline{92.0} & \underline{59.5} & \textbf{1.1} & \textbf{3.9} & 4.1 & \textbf{26.2} & \textbf{85.6} \\
\bottomrule
\end{tabular}}
\end{table*}

\subsection{Camera-Space Predictions}\label{s:res_cam}

WHAM, GVHMR, GEM and DuoMo predict separate camera-space and world-space motions.
\cref{tab:s_cam} complements their world-space results in \cref{tab:motion} with their camera-space predictions, lifted to the world frame with the camera that each method receives.
It additionally includes MoRo, for which the two spaces coincide under its static-camera assumption.
The camera-space predictions of WHAM, GVHMR, GEM and DuoMo are well aligned with the image but exhibit substantially higher jitter and foot sliding than \method, which recovers a single motion that is both plausible and image-aligned.
On RICH, \method achieves the lowest RTE but ranks second in W-MPJPE and WA-MPJPE to the camera-space prediction of DuoMo, which uses ground-truth camera information.

\subsection{Baselines Retrained with BEDLAM2}\label{s:res_more}

To disentangle the contribution of the training data, we retrain Human3R~\cite{chen2026human3r}, GVHMR and DuoMo with BEDLAM2 added to their original training data.
As \cref{tab:s_b2} shows, \method remains the most accurate on EMDB-2 even against these retrained baselines, while using no ground-truth camera information.

\subsection{Robustness to Partial Observation}\label{s:res_occ}

\begin{table}[t]
\centering
\caption{\textbf{Results on EgoBody-Occ}~\cite{qian2026moro} for methods without (w/o) and with (w/) scene reconstruction. Best in \textbf{bold}, second best \underline{underlined}.}
\label{tab:s_occ}
\setlength{\tabcolsep}{3pt}
\setlength{\aboverulesep}{0pt}
\setlength{\belowrulesep}{0pt}
\resizebox{\columnwidth}{!}{%
\begin{tabular}{clccccccc}
\toprule
 & & & & \multicolumn{2}{c}{MPJPE$\downarrow$} & & & \\
\cmidrule(lr){5-6}
 & Method & W-MPJPE$\downarrow$ & WA-MPJPE$\downarrow$ & \textit{-vis} & \textit{-occ} & Jitter$\downarrow$ & FS$\downarrow$ & Reproj.$\downarrow$ \\
\midrule
 & WHAM~\cite{shin2024wham} & 152.9 & 97.7 & 91.2 & 124.6 & 10.3 & \underline{2.7} & 64.8 \\
 & GVHMR~\cite{shen2024gvhmr} & 142.4 & 90.5 & 67.4 & 116.3 & 25.1 & 3.8 & 47.2 \\
 & RoHM~\cite{zhang2024rohm} & 136.7 & 89.7 & 75.8 & 101.7 & 12.7 & 3.3 & 18.1 \\
 & DuoMo~\cite{wang2026duomo} & 88.5 & 58.4 & 52.0 & 72.7 & \underline{2.9} & \textbf{1.8} & 25.4 \\
\multirow{-5}{*}{\rotatebox[origin=c]{90}{w/o scene}} & MoRo~\cite{qian2026moro} & \textbf{61.1} & \textbf{40.5} & \textbf{37.8} & \textbf{48.5} & 4.6 & 3.2 & \textbf{8.3} \\
\midrule
 & Human3R~\cite{chen2026human3r} & 154.7 & 97.7 & 68.7 & 107.8 & 142.3 & 23.5 & 38.6 \\
\cmidrule(l){2-9}
\rowcolor[gray]{.92} \cellcolor{white} & Ours-Recon & 98.8 & 67.0 & 44.2 & 70.5 & 149.9 & 22.6 & \underline{11.2} \\
\rowcolor[gray]{.92} \cellcolor{white}\multirow{-3}{*}{\rotatebox[origin=c]{90}{w/ scene}} & \textbf{Ours} & \underline{87.8} & \underline{57.2} & \underline{41.7} & \underline{59.3} & \textbf{2.0} & 3.2 & 12.3 \\
\bottomrule
\end{tabular}}
\end{table}

EgoBody-Occ~\cite{qian2026moro} is a subset of 17 third-view videos of EgoBody~\cite{zhang2022egobody} with severe body occlusions, selected following RoHM~\cite{zhang2024rohm} and disjoint from the EgoBody training split.
Following MoRo, \cref{tab:s_occ} additionally reports the MPJPE of the visible and the occluded joints and includes RoHM, a diffusion-based method for motion reconstruction under occlusion.
The refinement stage reduces the error of the occluded joints, as the motion prior infers the hidden body parts, and reduces the jitter by about two orders of magnitude at the cost of a slightly higher reprojection error.
\method ranks second only to MoRo, which is designed for occlusions under a static camera, draws half of its training videos from EgoBody, compared with 15\,\% for \method, and uses the calibrated intrinsics.
The videos on our project page provide qualitative examples of this robustness to partial observation.

\subsection{Number of Decoding Steps}\label{s:res_abl}

\cref{tab:s_steps} ablates the number of decoding steps of the refinement stage on EMDB-2.
To isolate the effect of the decoding itself, we disable the test-time guidance in this experiment.
Increasing the number of steps from one to five slightly reduces the W-MPJPE and the foot sliding, whereas additional steps yield no further improvement.
We therefore employ five decoding steps.

\begin{table}[t]
\centering
\caption{\textbf{Number of decoding steps} of the refinement stage on EMDB-2, without test-time guidance. W: W-MPJPE, WA: WA-MPJPE, Jit.: jitter, Rep.: reprojection error, in the units of \cref{tab:motion}. Best in \textbf{bold}, second best \underline{underlined}.}
\label{tab:s_steps}
\setlength{\tabcolsep}{4pt}
\small
\begin{tabular}{c|cccccc}
\toprule
Steps & W$\downarrow$ & WA$\downarrow$ & RTE$\downarrow$ & Jit.$\downarrow$ & FS$\downarrow$ & Rep.$\downarrow$ \\
\midrule
1 & 166.9 & \underline{60.3} & 1.37 & 6.1 & 8.0 & \textbf{25.4} \\
2 & 166.1 & \textbf{60.2} & 1.37 & \underline{6.0} & \underline{7.3} & \textbf{25.4} \\
\rowcolor[gray]{.92} 5 & \textbf{165.0} & \underline{60.3} & 1.37 & \textbf{5.8} & \textbf{7.0} & \textbf{25.4} \\
10 & \underline{165.2} & 60.4 & 1.37 & \textbf{5.8} & \textbf{7.0} & \underline{25.5} \\
\bottomrule
\end{tabular}
\end{table}

\section{Run Time}\label{s:runtime}

The full pipeline requires 389\,ms per frame (\cref{tab:s_runtime}), of which preprocessing accounts for 91\,ms, while Pi3X and the test-time guidance dominate the remainder.
For videos with simple motion and little occlusion, fewer decoding steps or a lighter test-time guidance offer a favorable trade-off between accuracy and run time (\cref{tab:ablation}b and \cref{tab:s_steps}).

\begin{table}[t]
\centering
\caption{\textbf{Run time} of each component on a single NVIDIA H200 GPU, in ms per frame, amortized over videos with a single person.}
\label{tab:s_runtime}
\setlength{\tabcolsep}{4pt}
\small
\begin{tabular}{lc}
\toprule
Component & Time \\
\midrule
\multicolumn{2}{l}{\textit{Preprocessing}} \\
\quad SAM~3 video tracking & 72.9 \\
\quad ViTPose++ keypoints & 18.1 \\
\multicolumn{2}{l}{\textit{Reconstruction stage}} \\
\quad PromptHMR & 19.4 \\
\quad Pi3X & 121.1 \\
\quad Scale fitting & 9.4 \\
\quad Stitching & 11.0 \\
\multicolumn{2}{l}{\textit{Refinement stage}} \\
\quad Motion generation & 16.0 \\
\quad Test-time guidance & 120.8 \\
\midrule
Total & 388.7 \\
\bottomrule
\end{tabular}
\end{table}

\section{Limitations}\label{s:limits}

As with other tracking-based methods, the quality of the reconstruction depends on the person tracks of SAM~3~\cite{carion2025sam3}, and identity switches or long tracking gaps can reduce the temporal coherence of the recovered motion.
Moreover, while the refinement stage improves the plausibility of the motion, it builds on the per-frame estimates of PromptHMR~\cite{wang2025prompthmr}, so that large pose errors or a depth bias of PromptHMR may persist in the motion and in the metric scale.
The scene guidance operates on the reconstructed geometry, which can be incomplete where people occlude the scene, and the contact energy is therefore most effective for people who move across visible ground.
Finally, \method targets offline reconstruction, and running two foundation models and the test-time guidance on every window does not yet allow real-time operation (\cref{s:runtime}).

\end{document}